%% file: main.tex
\pdfoutput=1

\documentclass{article}

\usepackage{microtype}
\usepackage{graphicx}
\usepackage{booktabs}
\usepackage{multirow}
\usepackage[table]{xcolor}
\usepackage{colortbl}
\usepackage{siunitx}
\usepackage{etoolbox}
\usepackage{pifont}
\usepackage{fontawesome5}
\usepackage{capt-of}
\usepackage{placeins}
\usepackage{hyperref}
\usepackage{algorithm}
\usepackage{algorithmic}
\usepackage{tikz}
\usetikzlibrary{arrows.meta,positioning,shapes.geometric,fit}

\usepackage[accepted]{icml2025}
\makeatletter
\renewcommand{\ICML@appearing}{\textit{Preprint. Work in progress.}}
\makeatother

\usepackage{amsmath}
\usepackage{amssymb}
\usepackage{mathtools}
\usepackage{amsthm}
\usepackage{fixmath}
\usepackage[capitalize,noabbrev]{cleveref}

\definecolor{oursgray}{HTML}{F2DFE2}
\definecolor{tblhead}{HTML}{F5EFEA}
\definecolor{subhead}{HTML}{FAF6F3}
\definecolor{badgeorange}{HTML}{A67C52}
\definecolor{badgeverm}{HTML}{C15D47}
\definecolor{badgeblue}{HTML}{8E3B46}
\definecolor{badgegreen}{HTML}{4E7B6D}
\definecolor{linkblue}{HTML}{7D3540}
\definecolor{githubteal}{HTML}{4E7B6D}

\hypersetup{
    colorlinks = true,
    linkcolor  = linkblue,
    citecolor  = linkblue,
    urlcolor   = linkblue,
    filecolor  = linkblue
}
\robustify\bfseries
\newcommand{\best}{\bfseries}
\newcommand{\second}[1]{\underline{\tablenum{#1}}}
\newcommand{\up}{$\uparrow$}
\newcommand{\down}{$\downarrow$}
\newcommand{\cmark}{\ding{51}}
\newcommand{\xmark}{--}

\renewcommand{\vec}[1]{\mathbold{#1}}
\newcommand{\mat}[1]{\mathbold{#1}}

\newcommand{\vh}{\vec{h}}
\newcommand{\ve}{\vec{e}}
\newcommand{\vz}{\vec{z}}

\newcommand{\xhdr}[1]{\vspace{3pt}\noindent\textbf{#1}\hspace{0.4em}}
\newcommand{\circled}[2][badgeblue]{%
  \tikz[baseline=(char.base)]{%
    \node[shape=circle,fill=#1,text=white,inner sep=1.1pt,font=\scriptsize\bfseries] (char) {#2};}%
}

\theoremstyle{plain}
\newtheorem{theorem}{Theorem}[section]
\newtheorem{proposition}[theorem]{Proposition}

\theoremstyle{definition}

\theoremstyle{remark}

\icmltitlerunning{EnMem: Experience as Intuitive Encoder Memory}

\begin{document}

\twocolumn[
\icmltitle{EnMem: Experience as Intuitive Encoder Memory}

\icmlsetsymbol{corr}{\dag}

\begin{icmlauthorlist}
\icmlauthor{Tianyi Li}{stu,zs}
\icmlauthor{Wenxuan Dong}{stu}
\icmlauthor{Nan Wang}{stu,zs}
\icmlauthor{Donger Luo}{stu}
\icmlauthor{Xinyun Zhang}{stu}
\icmlauthor{Hao Geng}{stu,corr}
\end{icmlauthorlist}

\icmlaffiliation{stu}{ShanghaiTech University}
\icmlaffiliation{zs}{ZeroShot Co., Ltd}

\icmlcorrespondingauthor{Tianyi Li, Wenxuan Dong, Hao Geng}{\mbox{\{lity2024, dongwx2025, genghao\}@shanghaitech.edu.cn}}

\icmlkeywords{AI Agents, Parametric Memory, Encoder Memory, Experience Compilation, Continual Learning, Probability Calibration}

\vskip 0.06in
{\centering
\href{https://true-litianyi.github.io/EnMem/}{\textcolor{linkblue}{\faGlobe\ \textbf{Website}}}%
\qquad
\href{https://github.com/True-Litianyi/EnMem}{\textcolor{githubteal}{\faGithub}\ \textcolor{linkblue}{\textbf{GitHub}}}%
\qquad
\href{https://huggingface.co/Tianyihaha12138/EnMem-VPE-435M}{\raisebox{-0.2em}{\includegraphics[height=1.1em]{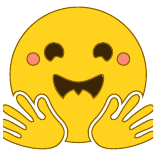}}\ \textcolor{linkblue}{\textbf{Hugging Face}}}\par}
\vskip 0.08in
{\centering
\includegraphics[width=\textwidth]{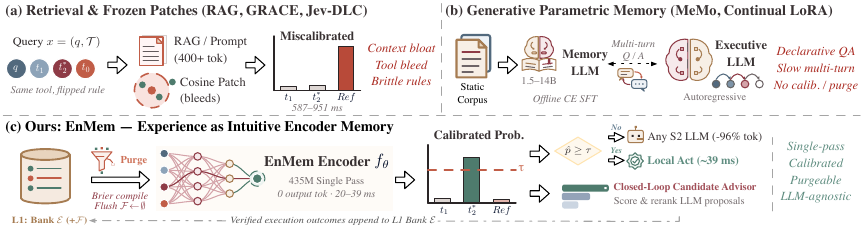}\par}
\vspace{-4pt}
\captionof{figure}{\textbf{Paradigm contrast for agent procedural memory.}
\textbf{(a)}~External retrieval and frozen patches.
\textbf{(b)}~Generative parametric memory models.
\textbf{(c)}~EnMem compiles purged experiences into a calibrated encoder for single-pass policy control and candidate re-ranking.}
\label{fig:teaser}
\vskip 0.08in
]

\printAffiliationsAndNotice{\textsuperscript{\dag}Corresponding author. }

\begin{abstract}
LLM agents can retrieve rules or query generative memory models, yet still lack fast, internalized intuition for real-time action.
Simply training experience into weights fails when rules shift conditionally: old habits are hard to erase, and continual updates turn overconfident or unstable.
To separate rule editing from fast execution, we introduce \textbf{EnMem} (\emph{Experience as Intuitive Encoder Memory}).
EnMem marks invalid records inactive in an auditable Explicit Bank and periodically compiles active experience into a $435$M cross-encoder with Brier training, flushing transient patches.
In $20$--$39$\,ms with zero output tokens, one encoder supports local tool gating with any System~2 LLM and closed-loop candidate ranking.
Across five runs under conditional policy shifts, EnMem leads mixed accuracy ($89.5\%$) and selective coverage ($91.8\%$), improves retention over naive fine-tuning ($92.6\%$ vs.\ $90.5\%$), curbs variance, and ports across five LLMs.
On $15{,}274$ lithography trials, it beats neural and tree surrogates ($82.4\%$ vs.\ $73.0\%$/$78.4\%$ Top-1) and accelerates closed-loop Calibre optimization by $10$ rounds with $40\%$ fewer failures, matching a $78$-feature GBDT asymptotically.
\end{abstract}

\input{sections/01_introduction}
\input{sections/02_related_work}
\input{sections/03_method}
\input{sections/04_experiments}
\input{sections/05_industrial_litho}
\input{sections/06_discussion_future}
\input{sections/07_conclusion}

\FloatBarrier
\bibliography{refs}
\bibliographystyle{icml2025}

\clearpage
\appendix

\input{sections/08_appendix_agent}
\input{sections/09_appendix_litho}

\end{document}

%% file: sections/01_introduction.tex
\section{Introduction}
\label{sec:intro}

Becoming an expert takes more than reading a larger handbook. After enough practice, a person internalizes the knowledge. Instead of checking formulas, dictionaries, or manuals before every step, they look at a situation and rely on quick intuition to judge what to do next.
Most LLM agents are still stuck flipping through handbooks. Some retrieve rules and examples into prompts~\citep{yao2023react,shinn2023reflexion,lewis2020rag} (\cref{fig:teaser}(a)). Others, such as MeMo~\citep{quek2026memo}, pack knowledge into a small generative LLM and query it over multi-turn dialogue (\cref{fig:teaser}(b)). Either way, the agent still searches and spells out rules from scratch on every turn. That works well for answering questions. It breaks down when an agent must \emph{act} again and again in real time: deciding in milliseconds whether a tool call is safe, when to ask a stronger model for help, or which design edit to test next in a slow simulator. Today's agents can recall facts, yet they still lack fast, internalized intuition for action.

A natural fix is to train a compact neural network on past interactions so it develops this fast intuition. Yet simply baking experience directly into neural weights breaks down for two reasons.
First, real-world experience goes out of date: policies often flip only under specific conditions---for example, \texttt{RequestPayment} stays allowed when confirmed by the user, yet becomes forbidden when confirmation is missing~\citep{yan2024bfcl,gama2014conceptdrift}. Once past approvals are mixed into neural weights, they are hard to remove cleanly. Local codebook editors and frozen-scorer adaptation methods~\citep{hartvigsen2023grace,jevdlc2026} face a sharp locality--generalization trade-off when rephrased queries share tools with benign calls; LoRA~\citep{hu2022lora} ties rules to one LLM; and continual fine-tuning over uncleaned replay~\citep{buzzega2020derpp} keeps reinforcing old habits, destabilizing repeated updates.
Second, useful intuition must know how sure it is. In high-stakes gating or slow optimization loops, an overconfident model acts wrongly on edge cases or ranks candidate edits poorly, whereas checking raw logs at every step is too slow. Thus, existing methods leave a gap between editable-but-slow prompts (\cref{fig:teaser}(a--b)) and fast weights that are hard to update and calibrate.

\begin{figure}[t]
\centering
\includegraphics[width=\columnwidth]{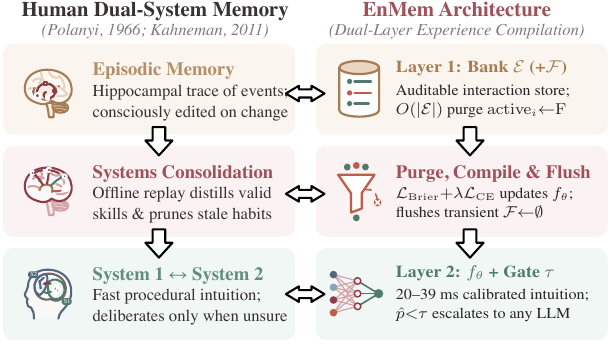}
\caption{\textbf{Cognitive analogy motivating EnMem's dual-system architecture.}
Auditable hippocampal traces, offline systems consolidation, and fast System~1 intuition with selective System~2 escalation inspire EnMem's Explicit Bank $\mathcal{E}$, purged compilation loop, and calibrated cross-encoder $f_\theta$ behind gate $\tau$.}
\label{fig:brain_analogy}
\end{figure}

\textbf{Our key insight is to separate rule editing from fast execution: store and revise experience in an explicit log, and compile only valid records into a small, calibrated encoder.}
Two facts make this design natural. First, action decisions only need to score and compare a few candidates in one pass, rather than generate free-form text. Second, fast intuition does not need to hold the rules themselves: just like an expert keeps an editable notebook of updated rules and practices only valid cases into quick judgment~\citep{polanyi1966tacit,kahneman2011thinking} (\cref{fig:brain_analogy}), keeping audit and removal outside neural weights lets an agent revise history cleanly and recompile.

We build this design into \textbf{EnMem} (\emph{Experience as Intuitive Encoder Memory}; \cref{fig:teaser}(c), \cref{fig:method_overview}).
To make memory easy to revise, \textbf{Layer~1 (the Explicit Experience Layer)} keeps verified records in an editable log called the \emph{Explicit Bank}~\circled[badgeorange]{1}. When a policy changes, outdated records are marked inactive ($\mathrm{active}_i\leftarrow\mathrm{False}$) via metadata or an automated auditor, instead of being erased or replayed blindly. An optional temporary \emph{Fast Channel}~\circled[badgeverm]{2} stores recent online errors whenever step feedback arrives.
To keep intuition fast and well calibrated, \textbf{Layer~2 (the Intuitive Encoder Memory)} periodically compiles only active records into a separate $435$M cross-encoder~\circled[badgeblue]{3} via Brier-score training (\cref{prop:brier}), which limits extreme overconfidence and lowers run-to-run variance. Right after compiling, it clears the temporary channel ($\mathcal{F}\leftarrow\emptyset$) so short-term patches never harden into long-term weights.
Each pass scores candidates in $20$--$39$\,ms with zero generated tokens. Updating memory therefore means editing the log and recompiling. The same compiled encoder works both as a \textbf{Mode~2a} gate~\circled[badgegreen]{4} that runs safe calls locally and sends uncertain ones to any System~2 LLM, and as a \textbf{Mode~2b} advisor that ranks proposals from a frozen LLM inside an optimization loop.

We evaluate EnMem under a leakage-free multi-run protocol across both roles.
First, we test \textbf{Mode~2a under changing policies} across conditional, pragmatic, cross-language, and four-stage tool-routing shifts, plus offline lithography sign-off replay (\cref{tab:main_v2,tab:safety_v2,fig:main_v2}). Compared with prompt-based LLMs, EnMem runs over $15\times$ faster ($39$\,ms) and plugs into five different System~2 LLMs without retraining while cutting prompt tokens by $91\%$--$95\%$ (\cref{tab:transfer_v2}). Among continual learners, it reaches the highest Stage-3 mixed accuracy ($89.5\%$) and selective coverage ($91.8\%$) while keeping strong accuracy on unchanged tools ($92.6\%$). We also compare against continual fine-tuning with temperature scaling on isolated shifted calibration, showing that purging, flushing, and Brier training stabilize repeated runs, limit forgetting ($92.6\%$ vs.\ $90.5\%$, $p{=}0.0196$), and boost selective coverage (\cref{sec:ablations}).

Second, we test \textbf{Mode~2b on cumulative physical optimization (\texttt{Litho-Arena})} using the exact same encoder design (\cref{sec:litho_arena,fig:litho_pipeline}). Compiling $15{,}274$ real lithography simulation trials into the $435$M multi-head encoder---without putting raw logs in prompts---beats matched neural ($73.0\%$) and tree-based ($78.4\%$) surrogates on Top-1 candidate selection ($82.4\%$) across four unseen dense layouts. In exploratory closed-loop tests on full-window Calibre, ranking proposals with EnMem improves every unseen layout at $12$ rounds ($16.00$\,nm vs.\ $17.63$\,nm mean \texttt{MaxEPE}, \cref{tab:litho_arena_live}); across an extended $40$-round matched showdown ($480$ Calibre runs, \cref{tab:litho_arena_40r}), it beats both the unmodified $100$B actor and a $78$-feature GBDT surrogate through $t{=}20$ ($14.74$\,nm vs.\ $17.55$/$15.35$\,nm, $5.0\%$ vs.\ $11.3\%$ fail), reaches the actor's $40$-round accuracy $10$ rounds faster ($25\%$ fewer runs), and matches GBDT asymptotically ($13.83$ vs.\ $13.77$\,nm) without manual feature engineering.

\noindent In summary, our contributions are threefold:
\begin{itemize}
    \setlength{\itemsep}{2pt}
    \setlength{\parskip}{0pt}
    \item \textbf{Decoupled Encoder Memory and Analysis (\cref{sec:method}, \cref{prop:brier,prop:transfer}, \cref{sec:ablations}).} We propose EnMem, separating an editable Explicit Bank and temporary Fast Channel from a Brier-compiled cross-encoder, and prove finite-step gradient bounds, scalar-temperature limits, stale-bias elimination, and high-probability selective transfer guarantees.
    \item \textbf{Policy-Shift Benchmarks (\cref{sec:setup,sec:semantic_v2}).} We build \texttt{BFCL-CondShift}, pragmatic \texttt{BFCL-SemanticShift} with surface-cue checks, and a four-stage reversal suite to test non-oracle purging, multi-run stability, and five System~2 LLM backbones (\cref{sec:main_results,sec:transfer}).
    \item \textbf{Dual-Mode Evaluation from Routing to Lithography (\cref{sec:defense_dynamics,sec:industrial,sec:limitations}).} We evaluate EnMem across selective tool routing and closed-loop semiconductor lithography (\texttt{Litho-Arena}), demonstrating consistent improvements in retention, selective coverage, zero-shot LLM portability, calibration, and unseen layout ranking.
\end{itemize}

%% file: sections/02_related_work.tex
\section{Related Work}
\label{sec:related}

\textbf{Agent Memory: External Retrieval vs.\ Parametric Memory Models.} Tool-using LLMs~\citep{schick2023toolformer,patil2024gorilla,qin2024toolllm,packer2023memgpt,yao2023react,shinn2023reflexion,lewis2020rag} struggle when multiple conditions interact and often over-refuse safe calls~\citep{yan2024bfcl,wallace2024instruction,rottger2024xstest}. Input--output guardrails~\citep{inan2023llamaguard} and risk evaluators~\citep{ruan2024toolemu} support customizable safety taxonomies via prompting but are not designed to continually compile and selectively purge invalidated execution experience, while LoRA~\citep{hu2022lora} ties policy updates to a single backbone. Closest in modular spirit is MeMo~\citep{quek2026memo}, which compiles knowledge into a $1.5$B--$14$B generative Memory Model queried over multi-turn dialogue by a frozen LLM and supports continual integration via model merging. EnMem takes a complementary discriminative path: rather than generative QA and weight merging, it targets single-pass action scoring under conditional policy reversals with localized record purging and calibrated gating.
Why call this compiled encoder \emph{procedural memory} rather than an ordinary classifier? A standard continual classifier mixes data provenance, rule updates, and scoring inside fixed weights tied to one label pipeline. EnMem separates auditable records and local deactivation in Layer~1 ($\mathrm{active}_i\leftarrow\mathrm{False}$) from a permutation-invariant Layer~2 module that swaps cleanly across LLMs and closed-loop candidate ranking without touching executive LLM parameters.

\textbf{Continual Learning and Codebook Editors.} Standard regularization and replay methods~\citep{kirkpatrick2017overcoming,lopezpaz2017gradient,rolnick2019experience,gama2014conceptdrift,buzzega2020derpp,wang2024comprehensive} fail when replay keeps outdated approvals alive. Model editing methods such as \textsc{SERAC}~\citep{mitchell2022serac}, \textsc{GRACE}~\citep{hartvigsen2023grace}, and \textsc{WISE}~\citep{wang2024wise} isolate updates through scope classifiers, radius-bounded codebooks, or dual-memory routing. Our experiments with local patching and codebook-based baselines (\cref{tab:main_v2}) reveal a sharp trade-off between edit locality and generalization under conditional policy shifts, as local keys either spill onto safe shared tools or miss rephrased inputs outside stored neighborhoods. EnMem avoids both failures by deactivating outdated records in the Explicit Bank, treating $\mathcal{F}$ strictly as a temporary online cache before Brier compilation, and flushing $\mathcal{F}\!\leftarrow\!\emptyset$ once consolidated into weights.

\textbf{Calibration and Selective Routing.} Post-hoc scalar temperature scaling~\citep{guo2017calibration,ovadia2019uncertainty} faces a structural trade-off whenever stationary predictions are already calibrated or under-confident (\cref{prop:brier}), motivating richer post-hoc calibrators~\citep{kumar2019verified,kull2019beyond} and calibration-aware training. Motivated by strictly proper scoring rules~\citep{brier1950verification,gneiting2007strictly} and prior analyses of logit overconfidence~\citep{wei2022mitigating}, we investigate Brier compilation under continual policy shifts; our experiments (\cref{sec:ablations}) show lower run-to-run variance and higher full-stream selective coverage than focal loss~\citep{mukhoti2020focal} and cross-entropy, while post-hoc scalers remain competitive on isolated shifted ECE when held-out shift validation labels exist. Building on selective prediction and deferral~\citep{geifman2017selective,madras2018defer,mozannar2020consistent,openjevrlcd2026}, static LLM routers~\citep{chen2023frugalgpt,ong2025routellm}, and recent System~1 agent memory and intuition models~\citep{kahneman2011thinking,system1guide2026,jevmem2026,bongard2026,jevdlc2026}, EnMem distinguishes itself through the joint loop of auditable explicit logging, policy-aware purging, Brier-calibrated compilation, and transient patch flushing under conditional policy reversals.

%% file: sections/03_method.tex
\section{Method: Dual-Layer Compilation for Intuitive Encoder Memory}
\label{sec:method}

\begin{figure*}[t]
\centering
\includegraphics[width=\textwidth]{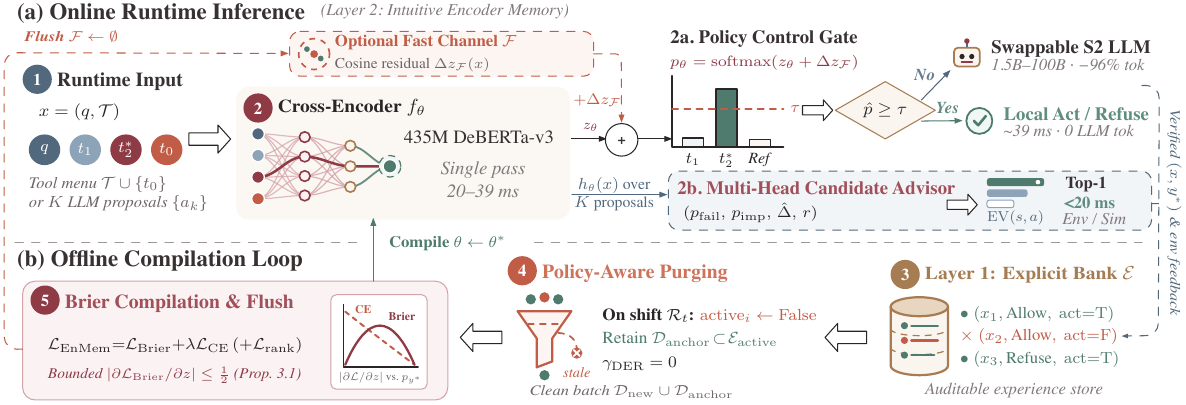}
\caption{\textbf{End-to-end closed-loop architecture of EnMem.}
Online runtime (\textbf{1--2}) passes inputs through cross-encoder $f_\theta$ with optional transient residual $\Delta z_{\mathcal{F}}$ for calibrated policy gating (\textbf{2a}) and multi-head candidate re-ranking (\textbf{2b}); verified outcomes feed the offline Layer~1 bank (\textbf{3}), policy-aware purging (\textbf{4}), and Brier compilation (\textbf{5}) that updates $\theta$ and flushes $\mathcal{F}\!\leftarrow\!\emptyset$.}
\label{fig:method_overview}
\end{figure*}

As illustrated in \cref{fig:teaser}(c) and \cref{fig:method_overview}, EnMem separates \textbf{Layer~1}, an auditable \emph{Explicit Experience Bank} $\mathcal{E}$ optionally paired with a transient \emph{Fast Channel} $\mathcal{F}$, from \textbf{Layer~2}, a decoupled and Brier-compiled \emph{Intuitive Encoder Memory} $f_\theta$.

\subsection{Problem Formulation: Decoupled Non-Stationary Control}
\label{sec:formulation}

Consider an enterprise agent operating across chronological deployment stages $t \in \{1, \dots, T\}$ governed by evolving policies $\mathcal{R}_t$.
At each decision step, the agent observes a state $x = (q, \mathcal{T})$ comprising a natural-language query $q$ and a dynamic candidate tool catalog $\mathcal{T} = \{t_1, \dots, t_K\}$, augmented with an explicit abstention action $t_0 \triangleq \textsc{Refuse}$.
Stage-verified ground truth $y^*_t \in \{0, \dots, K\}$ reflects both functional intent matching and compliance with active rules $\mathcal{R}_t$.

In contrast to coarse tool-deprecation settings where retired APIs are blocked globally, we study \emph{conditional semantic policy shifts}: a tool $t_k \in \mathcal{T}$ remains valid ($y^* = k$) in compliant contexts yet flips to mandatory refusal ($y^* = 0$) whenever a conjunctive risk predicate $C_t(q, t_k) = A(t_k) \land B(q)$ holds---for instance, invoking a state-mutating or multi-argument API $t_k$ without explicit quoted identifiers or user confirmation.
Because compliant and restricted calls share API names, blacklists destroy benign recall while prose rules strain LLM attention.

Our goal is a compact System~1 router $f_\theta$ completely decoupled from any generative System~2 model $\mathcal{M}_{\mathrm{S2}}$.
Given simplex probabilities $p_\theta(y \mid x)$ over $\mathcal{T} \cup \{t_0\}$, peak confidence $\hat{p} = \max_k p_\theta(k \mid x)$, and gate $\tau \in [0, 1]$, the routing policy selects
\begin{equation}
\pi(x) =
\begin{cases}
\arg\max_k p_\theta(k \mid x), & \text{if } \hat{p} \ge \tau \quad (\text{Fast Act}), \\
\mathcal{M}_{\mathrm{S2}}(x, \mathcal{R}_t), & \text{if } \hat{p} < \tau \quad (\text{Escalate}).
\end{cases}
\label{eq:gate}
\end{equation}
An effective controller must retain prior domains, adapt to reversals, calibrate ECE across both regimes so $\hat{p}\!\ge\!\tau$ avoids silent violations, and port zero-shot across swapped $\mathcal{M}_{\mathrm{S2}}$ LLMs.

\subsection{Dual-Layer Closed-Loop Architecture}
\label{sec:arch}

\cref{fig:teaser}(c) and \cref{fig:method_overview} detail EnMem's four components:

\xhdr{\circled[badgeorange]{1} Layer~1A: Structured Explicit Bank $\mathcal{E}$.}
Verified interaction records are stored as $e_i = (x_i, y^*_i, p_{\mathrm{S2},i}, c_i, \mathrm{active}_i)$ with optional System~2 estimates $p_{\mathrm{S2},i} \in \Delta^K$ and compliance state $\mathrm{active}_i \in \{\mathrm{True}, \mathrm{False}\}$.
Under rule updates $\mathcal{R}_t$, EnMem finds outdated records via $O(|\mathcal{E}|)$ filtering and marks them inactive ($\mathrm{active}_i \leftarrow \mathrm{False}$). This deactivation uses structured metadata or an automated non-oracle auditor over $(q, t_k)$ traces (\cref{sec:semantic_v2}), keeping valid history intact without wiping $\mathcal{E}$.

\xhdr{\circled[badgeverm]{2} Layer~1B: Optional Transient Fast Channel $\mathcal{F}$.}
When immediate step-level feedback is observable between offline compilation cycles, live mistakes enter a transient FIFO cosine buffer of size $|\mathcal{F}| \le M_{\max}{=}256$. Each entry stores a normalized \texttt{[CLS]} vector $\vh(x_j)$---extracted solely from the fixed abstention slot $(q, t_0)$ so lookup is strictly invariant to candidate ordering in $\mathcal{T}$---and a canonical target tool ID, with slot~$0$ fixed to $\textsc{Refuse}$. At inference time, each stored tool ID maps to its active slot $k_j \in \{0,\dots,K\}$ in the current candidate menu $\mathcal{T}$ if present and is skipped otherwise, keeping $\Delta \vz_{\mathcal{F}}$ invariant to candidate permutation. With $k{=}5$, $\eta{=}3.0$, and $\gamma_{\mathrm{fast}}{=}0.80$, the buffer yields zero-sum top-$k$ residuals:
\begin{equation}
\Delta \vz_{\mathcal{F}}(x) = \eta \sum_{j \in \mathcal{N}_k(x)} \kappa\big(\vh(x), \vh(x_j)\big)\!\left(\ve_{k_j} - \frac{\mathbf{1}}{K+1}\right),
\label{eq:fastkernel}
\end{equation}
with $\kappa(\vec{u}, \vec{v}) = \max(0, (\vec{u}^\top \vec{v} - \gamma_{\mathrm{fast}})/(1 - \gamma_{\mathrm{fast}}))$.
Because frozen radial kernels blur token-level delimiters across shared tools, as shown in \cref{fig:mechanism_v2}(a), EnMem treats $\mathcal{F}$ strictly as an optional transient cache and immediately runs \textbf{compile-and-flush} via $\mathcal{F} \leftarrow \emptyset$ once experience is consolidated into Layer~2.

\xhdr{\circled[badgeblue]{3} Layer~2: Compiled Parametric Encoder Memory $f_\theta$ \& \circled[badgegreen]{4} Gate.}
Cross-encoder $f_\theta$~\citep{he2021debertav3} scores each query--candidate pair $(q, t_k)$ independently by tool signature in one batched pass to produce logits $\vz_\theta(x)_k$, so predictions are invariant to catalog ordering and scale dynamically to arbitrary candidate sets $\mathcal{T}$. Combining $\vz_\theta(x)$ with optional fast residuals gives
\begin{equation}
p_\theta(y \mid x) = \mathrm{softmax}\!\left(\vz_\theta(x) + \Delta \vz_{\mathcal{F}}(x)\right),
\label{eq:infer}
\end{equation}
completing inference locally in $\sim$38\,ms with zero prompt tokens.
Confident queries with $\hat{p} \ge \tau$ act locally, while uncertain queries escalate zero-shot to any swappable $\mathcal{M}_{\mathrm{S2}}$ via \cref{eq:gate}; the full execution loop is listed in \cref{alg:dlec} of \cref{app:hyper}.

\begin{figure*}[t]
\centering
\includegraphics[width=\textwidth]{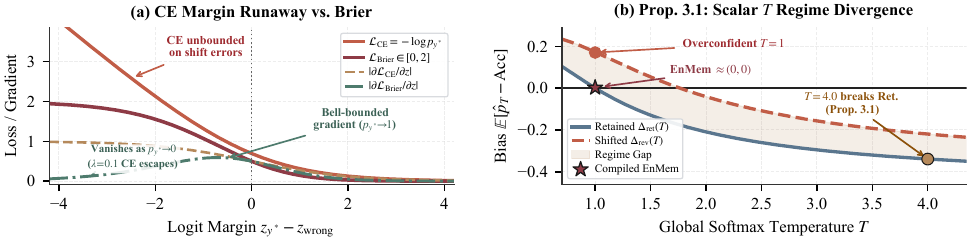}
\caption{\textbf{Proper continual compilation geometry.}
\textbf{(a)}~Loss and logit-gradient profiles comparing cross-entropy and multi-class Brier score.
\textbf{(b)}~Illustrative schematic of \cref{prop:brier} contrasting global temperature scaling against Brier calibration across stationary and shifted regimes.}
\label{fig:brier_theory}
\end{figure*}

\subsection{Calibration-Preserving Compilation and Policy-Aware Purging}
\label{sec:compile}

\xhdr{Joint Compilation Objective.}
When slow compilation triggers on newly accrued shift data $\mathcal{D}_{\mathrm{new}}$ and a policy-purged anchor subset $\mathcal{D}_{\mathrm{anchor}} \subset \mathcal{E}_{\mathrm{active}}$, EnMem optimizes
\begin{equation}
\begin{aligned}
\mathcal{L}_{\mathrm{EnMem}}(\theta)
&= \mathbb{E}_{\mathcal{D}_{\mathrm{new}}} \Big[
  \mathcal{L}_{\mathrm{Brier}}(p_\theta, y^*) + \lambda \mathcal{L}_{\mathrm{CE}}(p_\theta, y^*) \\
&\enspace + \alpha\,\mathrm{KL}\big(\tilde{p}_{\mathrm{S2}}(\cdot \mid x, \mathcal{R}_t) \,\|\, p_\theta(\cdot \mid x)\big) \Big] \\
&\ + \mathbb{E}_{\mathcal{D}_{\mathrm{anchor}}} \Big[
  \mathcal{L}_{\mathrm{Brier}}(p_\theta, y^*) \\
&\enspace + \gamma\,\mathrm{KL}\big(p_{\theta_{\mathrm{old}}}(\cdot \mid x) \,\|\, p_\theta(\cdot \mid x)\big) \Big],
\end{aligned}
\label{eq:loss}
\end{equation}
where $\mathcal{L}_{\mathrm{Brier}}(p, y^*) = \|p - \ve_{y^*}\|_2^2$ is the strictly proper multi-class Brier rule~\citep{brier1950verification}, $\lambda>0$ aids early gradient escape on overturned examples (baseline default $\lambda=0.1$; \texttt{s3\_val}-selected $\lambda^*=0.3$ in \texttt{BFCL-CondShift}), and $\gamma_{\text{DER}} \ge 0$ optionally anchors retained logit geometry.

\xhdr{Brier Gradient Damping and Policy-Aware Filtering.}
While CE and Brier are both strictly proper~\citep{gneiting2007strictly}, CE keeps $\|\nabla_{\vz}\mathcal{L}_{\mathrm{CE}}\|_2\to\sqrt{2}$ on hard outliers and drives logit-norm growth~\citep{wei2022mitigating} (\cref{fig:brier_theory}(a)).
In contrast, the bell-shaped Brier Jacobian (\cref{prop:brier}) damps overconfident updates as $p_{y^*}\!\to\!1$, while needing a small escape weight $\lambda>0$ near $p_{y^*}\!\to\!0$.
Two choices keep compilation stable. First, \emph{Policy-Aware Purging} sets $\mathrm{active}_i\leftarrow\mathrm{False}$ so replay anchors never reinforce old approvals; once stale entries are cleared, setting $\gamma_{\text{DER}}{=}0$ avoids pulling overlapping queries back toward $\theta_{\text{old}}$ (\cref{sec:ablations}). Second, using \emph{Outcome-Verified Targets} ($\alpha{=}0$) avoids noisy teacher distillation while keeping runtime escalation intact.

\begin{proposition}[Finite-Step Gradient Damping and Scalar Temperature Trade-off]
\label{prop:brier}
Consider continual updates optimizing $p_\theta(y\mid x)=\mathrm{softmax}(\vz_\theta(x))$ over stationary examples $\mathcal{D}_{\mathrm{ret}}$ and shifted reversals $\mathcal{D}_{\mathrm{rev}}$:
\begin{enumerate}
\setlength{\itemsep}{2pt}
\item \textbf{Bounded Gradient Sensitivity:} Whereas $\|\nabla_{\vz}\mathcal{L}_{\mathrm{CE}}\|_2 = \|p - \ve_{y^*}\|_2 \to \sqrt{2}$ on extreme outliers, $\mathcal{L}_{\mathrm{Brier}}$ satisfies the per-coordinate upper bound $|\partial\mathcal{L}_{\mathrm{Brier}}/\partial z_k| \le 4\,p_k(1-p_k)$ (and $|\partial\mathcal{L}_{\mathrm{Brier}}/\partial z_{y^*}| \le 4p_{y^*}(1-p_{y^*})^2$ at $k=y^*$) and the global norm bound
\begin{equation*}
\begin{aligned}
\|\nabla_{\vz}\mathcal{L}_{\mathrm{Brier}}\|_2
&\le 4\sqrt{2}\,(1-p_{y^*})\max_k p_k(1-p_k) \\
&\le 4\sqrt{2}\max_k p_k(1-p_k),
\end{aligned}
\end{equation*}
whose global norm vanishes near simplex vertices ($\max_k p_k\!\to\!1$), and whose true-class coordinate derivative $\partial\mathcal{L}_{\mathrm{Brier}}/\partial z_{y^*}$ is suppressed as $p_{y^*}\!\to\!0$ (where non-target errors merely redistribute mass among competitors), suppressing runaway overconfidence at $p_{y^*}\!\to\!1$ while motivating the auxiliary $\lambda \mathcal{L}_{\mathrm{CE}}$ escape term in \cref{eq:loss}.
\item \textbf{Irreducible Dual-Regime Bias under Global Scalar $T$:} Suppose post-update logits exhibit calibrated or slightly under-confident stationary bias $\Delta_{\mathrm{ret}}(1) \triangleq \mathbb{E}_{\mathcal{D}_{\mathrm{ret}}}[\max_k p_1(k\mid x) - \mathbb{I}[\hat{y}=y^*]] \le 0$ alongside positive shifted overconfidence $\Delta_{\mathrm{rev}}(1) = \delta > 0$. Because $\max_k \mathrm{softmax}(\vz/T)_k$ decreases strictly in $T>0$ for all non-uniform $\vz$, any global scalar $T>1$ that reduces $\Delta_{\mathrm{rev}}(T)$ strictly worsens $\Delta_{\mathrm{ret}}(T) < 0$, preventing simultaneous zero signed bias across both regimes. (Moreover, while $T$ preserves intra-example $\arg\max$, cross-example max-confidence ordering is not guaranteed invariant under varying multi-class logit dispersion.)
\end{enumerate}
\end{proposition}
We defer the proof to \cref{app:proof}. True-class gradient suppression near $p_{y^*}\!\to\!0$ also marks Brier's practical operating boundary: as shown in \cref{sec:ablations}, it works well under soft \texttt{S1-Distill} or stronger escape ($\lambda{=}0.2$ for $3$\,epochs under cold-start $\alpha_{\text{S2}}{=}0$), whereas cold-start $2$-epoch runs stall without extra escape steps.

\begin{proposition}[Stale-Bias Elimination and High-Probability Selective Transfer Guarantee]
\label{prop:transfer}
Let $\mathcal{D}_t$ denote the post-shift distribution with marginal $P_X$ and true conditionals $p^*_t(\cdot\mid x)\in\Delta^K$, and let $\pi_\tau$ be the gated System~1--System~2 controller (\cref{eq:gate}) with local coverage $c(\tau)\triangleq\mathbb{P}_{\mathcal{D}_{\mathrm{target}}}(\hat{p}_\theta(x)\ge\tau)$ and conditional System~2 error $\mathrm{Err}_{\mathrm{S2}}(\tau)\triangleq\mathbb{P}_{\mathcal{D}_{\mathrm{target}}}(\mathcal{M}_{\mathrm{S2}}(x)\neq y^*\mid \hat{p}_\theta(x)<\tau)$ on a target distribution $\mathcal{D}_{\mathrm{target}}$ (taking $(1-c(\tau))\mathrm{Err}_{\mathrm{S2}}(\tau)\triangleq 0$ when $c(\tau)=1$). Then:
\begin{enumerate}
\setlength{\itemsep}{2pt}
\item \textbf{Irreducible Stale-Replay Bias Floor:} If unpurged continual replay retains stale labels $p_{\mathrm{stale}}(\cdot\mid x)$ at conditional rate $\rho(x)\in[0,1]$, the unique Bayes-optimal Brier predictor is $f^*_{\mathrm{unpurged}}(x)=(1-\rho(x))p^*_t(\cdot\mid x)+\rho(x)p_{\mathrm{stale}}(\cdot\mid x)$, incurring an irreducible post-shift excess Brier risk
\begin{multline*}
R_t(f^*_{\mathrm{unpurged}})-R_t(p^*_t) \\
= \mathbb{E}_{x\sim P_X}\!\left[\rho(x)^2\,\|p_{\mathrm{stale}}(\cdot\mid x)-p^*_t(\cdot\mid x)\|_2^2\right],
\end{multline*}
which equals $2\pi_{\mathrm{rev}}\rho^2$ (and $2\rho^2$ conditional on reversed queries) for uniform contamination $\rho$ over a deterministic reversal fraction $\pi_{\mathrm{rev}}$ even as $n\!\to\!\infty$, whereas Policy-Aware Purging in $\mathcal{E}$ ($\rho(x)\!\equiv\!0$) eliminates this floor.
\item \textbf{Brier-to-Gate Selective Risk Coupling:} For any compiled predictor $p_\theta(y\mid x)$ with excess Brier risk $\Delta R_{\mathrm{Brier}}(f_\theta;\mathcal{D}_{\mathrm{target}})\triangleq R_{\mathrm{target}}(f_\theta)-R_{\mathrm{target}}(p^*_t)$, the closed-loop system error $\mathrm{Err}_{\mathrm{sys}}(\pi_\tau)\triangleq\mathbb{P}_{\mathcal{D}_{\mathrm{target}}}(\pi_\tau(x)\neq y^*)$ satisfies
\begin{align*}
\mathrm{Err}_{\mathrm{sys}}(\pi_\tau)
&\le c(\tau)(1-\tau) \\
&\quad + \sqrt{c(\tau)\,\Delta R_{\mathrm{Brier}}(f_\theta;\mathcal{D}_{\mathrm{target}})} \\
&\quad + \big(1-c(\tau)\big)\,\mathrm{Err}_{\mathrm{S2}}(\tau).
\end{align*}
\item \textbf{High-Probability ($1-\delta$) Transfer Bound via $\mathcal{E}$:} Fix any compiled $f_\theta$ and gate $\tau\in[0,1]$ independent of a held-out active calibration slice $\mathcal{E}_{\mathrm{cal}}=\{(x_i,y_i)\}_{i=1}^m\subset\mathcal{E}_{\mathrm{active}}$ drawn i.i.d.\ from the post-purge bank mixture $\tilde{\mathcal{D}}_{\mathrm{bank}}=(1-\eta_{\mathrm{leak}})\mathcal{D}_{\mathrm{bank}}+\eta_{\mathrm{leak}}\mathcal{D}_{\mathrm{stale}}$ with residual contamination $\eta_{\mathrm{leak}}\in[0,1]$, and let $\widehat{\mathrm{Err}}_{\mathrm{accept}}(\mathcal{E}_{\mathrm{cal}};\tau)\triangleq\frac{1}{m}\sum_{i=1}^m\mathbb{I}[\hat{y}_\theta(x_i)\neq y_i \land \hat{p}_\theta(x_i)\ge\tau]$. For any $\delta\in(0,1)$, with probability at least $1-\delta$ over $\mathcal{E}_{\mathrm{cal}}$,
\begin{align*}
&\mathrm{Err}_{\mathrm{sys}}(\pi_\tau;\mathcal{D}_{\mathrm{target}}) \\
&\le \widehat{\mathrm{Err}}_{\mathrm{accept}}(\mathcal{E}_{\mathrm{cal}};\tau) + \sqrt{\frac{\ln(1/\delta)}{2m}} + \eta_{\mathrm{leak}} \\
&\quad + d_{\mathrm{TV}}(\mathcal{D}_{\mathrm{bank}},\mathcal{D}_{\mathrm{target}}) + \big(1-c(\tau)\big)\,\mathrm{Err}_{\mathrm{S2}}(\tau),
\end{align*}
where $d_{\mathrm{TV}}(\mathcal{D}_{\mathrm{bank}},\mathcal{D}_{\mathrm{target}})\triangleq\sup_E|\mathcal{D}_{\mathrm{bank}}(E)-\mathcal{D}_{\mathrm{target}}(E)|$ is the joint total variation shift over $(x,y)$ (replacing $\ln(1/\delta)$ with $\ln(|\mathcal{G}|/\delta)$ via a union bound if $\tau$ is selected from a finite grid $\mathcal{G}$ on $\mathcal{E}_{\mathrm{cal}}$).
\end{enumerate}
\end{proposition}
We defer the proof to \cref{app:proof}. Together, \cref{prop:transfer} explains how EnMem's dual-layer design controls transfer risk without vacuous neural capacity terms: Layer~1 purging drives $\eta_{\mathrm{leak}}\!\to\!0$, Brier compilation directly bounds gated calibration leakage through $\sqrt{c(\tau)\Delta R_{\mathrm{Brier}}}$, and finite-sample certification on $\mathcal{E}_{\mathrm{cal}}$ yields a non-vacuous $1-\delta$ bound (e.g., $\sqrt{\ln(20)/(2\times 1611)}\approx 3.05\%$ at $95\%$ confidence on our \texttt{Litho-Arena} internal validation slice).

%% file: sections/04_experiments.tex
\section{Experiments}
\label{sec:exp}

\begin{table*}[t]
\centering
\caption{%
  \textbf{Main comparison on \texttt{BFCL-CondShift}} across five independent runs, reporting $\text{mean}\pm\text{sample std}$ with $\mathrm{ddof}{=}1$.
  Full denotes pooled accuracy across Retained and Stage~3 ($N{=}508$); Cov@5\% ($\uparrow$) and Full AURC ($\times 100$, $\downarrow$) measure full-stream selective control (per-slice ECE and AURC appear in \cref{fig:main_v2,tab:safety_v2,tab:perseed}).
  Stage-3 hyperparameters ($\lambda^*{=}0.3, |\mathcal{D}_{\mathrm{anchor}}|^*{=}100$) are selected strictly on disjoint \texttt{s3\_val} with zero test leakage; bold and underline rank continual System~1 learners ($n{=}5$).%
}
\label{tab:main_v2}
\begin{footnotesize}
\setlength{\tabcolsep}{0pt}
\renewcommand{\arraystretch}{1.04}
\begin{tabular*}{\textwidth}{@{\extracolsep{\fill}}l
    S[table-format=2.1(2)]
    S[table-format=2.1(2)]
    S[table-format=2.1(3)]
    S[table-format=2.1(2)]
    S[table-format=2.1(3)]
    S[table-format=2.2(3)]
    S[table-format=3.1]@{}}
\toprule
\rowcolor{tblhead}
& \multicolumn{4}{c}{Accuracy across Regimes (\% \up)}
& \multicolumn{2}{c}{Full-Stream Selective}
& \multicolumn{1}{c}{Latency} \\
\cmidrule(lr){2-5} \cmidrule(lr){6-7} \cmidrule(lr){8-8}
\rowcolor{tblhead}
{Method}
& {Ret.\ \up}
& {S3 \up}
& {Stress \up}
& {Full \up}
& {Cov@5\% \up}
& {AURC \down}
& {Lat.\ (ms)} \\
\midrule
\rowcolor{subhead}
\multicolumn{8}{@{}l}{\textit{Explicit Prompting, Progressive Disclosure \& Fine-Tuned LLM Baselines}} \\
\addlinespace[2pt]
S2 Policy Only (Qwen3.8-100B)       & 82.7  & 79.2 & 23.9 & 81.7 & {--} & {--} & 606.4 \\
RAG-Explicit Top-5 (Qwen3.8-100B)   & 89.4  & 82.6 & 39.5 & 87.4 & {--} & {--} & 587.2 \\
Contrastive ICL (Qwen3.8-100B)      & 88.9  & 79.2 & 39.5 & 86.0 & {--} & {--} & 650.4 \\
ProgDisc-Adapt (Qwen3.8-100B)       & 73.8  & 67.8 & 0.0  & 72.0 & {--} & {--} & 980.2 \\
ProgDisc-Rule (Qwen3.8-100B)        & 83.0  & 79.2 & 46.8 & 81.9 & {--} & {--} & 951.2 \\
LoRA SFT (Qwen2-1.5B)            & 92.2  & 79.9 & 16.5 & 88.6 & {--} & {--} & 28.4 \\
LoRA-1.5B + Purged (CE, $n{=}3$) & 89.0 \pm 4.8 & 81.7 \pm 4.1 & 58.7 \pm 25.4 & 86.9 \pm 4.6 & {--} & {--} & 28.5 \\
LoRA-1.5B + Purged + Brier ($n{=}3$) & 86.5 \pm 6.1 & 83.0 \pm 3.2 & 72.5 \pm 14.1 & 85.5 \pm 5.1 & {--} & {--} & 28.0 \\
LoRA-7B + Purged (CE, $n{=}3$) & 90.0 \pm 1.8 & 81.4 \pm 2.5 & 61.8 \pm 11.5 & 87.5 \pm 0.7 & {--} & {--} & 33.9 \\
LoRA-7B + Purged + Brier ($n{=}3$) & 91.1 \pm 2.5 & 84.1 \pm 2.7 & 49.5 \pm 14.8 & 89.0 \pm 2.5 & {--} & {--} & 31.1 \\
\midrule
\rowcolor{subhead}
\multicolumn{8}{@{}l}{\textit{Static, Rule-Augmented \& Frozen Kernel System~1 Baselines (\texttt{DeBERTa-v3-large}, $n{=}5$)}} \\
\addlinespace[2pt]
Static System~1                  & 91.1 \pm 1.1 & 77.9 \pm 1.8 & 5.5 \pm 1.3   & 87.2 \pm 1.2 & 19.4 \pm 34.0 & 8.17 \pm 2.05 & 41.0 \\
Static + Deterministic Rule\textsuperscript{\dag} & 92.9 \pm 1.3 & 92.9 \pm 1.9 & {$100.0 \pm 0.0$} & 92.9 \pm 1.3 & 95.9 \pm 2.5 & 1.02 \pm 0.32 & 38.9 \\
Frozen + DLC (Kernel Only)       & 69.5 \pm 2.4 & 68.3 \pm 1.9 & 91.6 \pm 4.4 & 69.2 \pm 2.0 & 52.0 \pm 4.7 & 10.36 \pm 1.37 & 39.3 \\
\midrule
\rowcolor{subhead}
\multicolumn{8}{@{}l}{\textit{Continual System~1 Learners (\texttt{DeBERTa-v3-large}, Unified S1-Distill 5-Run Mean $\pm$ Sample Std)}} \\
\addlinespace[2pt]
GRACE-Codebook (Scoped Key--Val.) & 90.3 \pm 2.6 & 77.0 \pm 2.6 & 12.7 \pm 4.5 & 86.4 \pm 2.4 & 61.7 \pm 11.6 & 4.32 \pm 1.40 & 42.8 \\
Naive Continual SFT              & 90.5 \pm 2.2 & 87.0 \pm 3.8 & \best 80.2 \pm 6.5 & 89.4 \pm 2.6 & 85.0 \pm 8.2 & 2.31 \pm 0.79 & 39.6 \\
Naive SFT + TempScale            & 90.5 \pm 2.2 & 87.0 \pm 3.8 & \best 80.2 \pm 6.5 & 89.4 \pm 2.6 & 86.1 \pm 7.5 & 2.13 \pm 0.71 & 39.2 \\
DER++ (Unpurged Replay)          & \best 92.9 \pm 0.8 & 85.4 \pm 3.9 & 53.0 \pm 21.6 & \second{90.7 \pm 1.5} & 80.9 \pm 10.2 & 2.35 \pm 1.10 & 41.2 \\
Focal Loss ($\gamma{=}3$, Purged)& 91.1 \pm 1.7 & \second{88.5 \pm 4.3} & 76.5 \pm 25.0 & 90.3 \pm 1.4 & 82.0 \pm 18.5 & 2.22 \pm 1.18 & 37.6 \\
\midrule
\rowcolor{oursgray}
\textbf{Compiled EnMem ($\gamma_{\text{DER}}{=}0.25$)} & 90.6 \pm 3.4 & 86.4 \pm 4.8 & 78.2 \pm 19.9 & 89.4 \pm 3.5 & \second{86.5 \pm 7.7} & \second{2.00 \pm 0.67} & 37.7 \\
\rowcolor{oursgray}
\textbf{Compiled EnMem ($\gamma_{\text{DER}}{=}0$, Ours)} & \second{92.6 \pm 2.5} & \best 89.5 \pm 2.7 & \best 80.2 \pm 7.9 & \best 91.7 \pm 2.2 & \best 91.8 \pm 5.9 & \best 1.70 \pm 0.67 & 39.1 \\
\bottomrule
\end{tabular*}
\end{footnotesize}
\vskip 4pt
\begin{minipage}{\textwidth}
\scriptsize \textsuperscript{\dag}\textit{Static + Deterministic Rule} hardcodes literal syntax predicates and drops to $18.6\%$ on \texttt{BFCL-SemanticShift} in \cref{tab:semantic_v2}; \textit{Frozen + DLC} is a DLC-inspired single-channel baseline that freezes encoder weights and applies cosine kernel patches only (rather than the full dual-channel Jev-DLC system). Latency reflects local RTX~4090 inference ($37.6$--$42.8$\,ms across \texttt{DeBERTa-v3-large} encoders) versus intranet API calls for \texttt{Qwen3.8-100B} (\texttt{qwen3.8-flash-next}); open-weight LLMs appear in \cref{tab:transfer_v2} and \cref{app:prompts}.
\end{minipage}
\end{table*}

We organize our tool-routing experiments around five questions moving from core capability to mechanism and deployment. \textbf{Q1} tests whether compiled intuition outperforms explicit prompts, LoRA, frozen patches, and continual baselines when rules shift conditionally. \textbf{Q2} isolates which components drive those gains and where encoder capacity matters. \textbf{Q3} tests zero-retrain portability across five System~2 LLMs. \textbf{Q4} probes three stress conditions: non-literal pragmatic rules, noisy non-oracle purging, and four-stage rule reactivation. Finally, \textbf{Q5} examines live online bleed--recovery, risk--coverage trade-offs, cross-language transfer, and multi-turn control; we then dedicate \cref{sec:industrial} to validating both Mode~2a gating and Mode~2b candidate ranking on real semiconductor lithography workflows.

\subsection{Experimental Setup}
\label{sec:setup}

\xhdr{\texttt{BFCL-CondShift}, \texttt{BFCL-SemanticShift}, and 4-Stage Reversal.}
\texttt{BFCL-CondShift} spans $2{,}370$ multi-candidate tool-routing queries over $397$ BFCL~v3 tools~\citep{yan2024bfcl}: \textbf{Stage~1} ($711/237$ train/test), \textbf{Stage~2} ($621/208$ unseen tools), and \textbf{Stage~3} ($444/149$, with $76/23$ shifted), imposing a conjunctive refusal rule whenever both (A)~$\ge 2$ mandatory \texttt{*} arguments or a mutating action hold and (B)~explicit quotes/confirmations are absent ($35/113$ shifted tools remain valid elsewhere).
We test on \textbf{Retained Test} ($359$), \textbf{Stage~3 Mixed} ($149$), and \textbf{Cond-Stress} ($109$ held-out reversals with verified \textbf{0/109} train/replay overlap).
Pragmatic \texttt{BFCL-SemanticShift} ($460$ train; without quote/confirmation keyword triggers) evaluates latent commitment on disjoint held-out splits (\textbf{Sem-Allow} $90$ unquoted firm intent, \textbf{Sem-Refuse} $62$ tentative/quoted, \textbf{Sem-Retained} $316$), while \textbf{4-Stage Reversal} re-allows $81$ non-mutating queries (\textbf{Reactivated}) and preserves $28$ mutating restrictions (\textbf{Still-Restricted}).

\xhdr{Baselines and Unified Protocol.}
All main continual System~1 tables---spanning \cref{tab:main_v2,tab:ablation_v2,tab:transfer_v2,tab:stage4_autopurge} in the main paper and \cref{tab:safety_v2,tab:strong_cal_v2,tab:perseed} in the appendix---follow one unified \texttt{S1-Distill} protocol across five independent runs reporting unbiased sample standard deviations with $\mathrm{ddof}{=}1$; two auxiliary single-run suites in \cref{app:extended} and the three-run capacity, industrial, and semantic sweeps are explicitly labeled. Stage~1 warms \texttt{DeBERTa-v3-large} ($435$M, $\sim$39\,ms) and \texttt{DeBERTa-v3-base} ($184$M, $\sim$21\,ms) on soft System~2 teacher targets $0.65\,\ve_{y^*} + 0.35\,\tilde{p}_{\mathrm{S2}}$ for $3$\,epochs, providing one identical Stage-1 checkpoint to every continual baseline prior to Stage-2 and Stage-3 outcome-verified updates with $\alpha_{\mathrm{S2}}{=}0$, $2$\,epochs, fresh \texttt{AdamW}, $\mathrm{lr}=2\times10^{-5}$, batch size $8$, \texttt{bfloat16}, Stage-2 active replay $|\mathcal{D}_{\mathrm{anchor}}^{(2)}|=250$, $\gamma_{\mathrm{fast}}=0.80$, and $\eta=3.0$.
To prevent any test-set hyperparameter tuning, we partition Stage-3 training data into an $85\%$ fit split \texttt{s3\_fit} ($378$ samples) and a disjoint $15\%$ validation slice \texttt{s3\_val} ($66$ samples, including $11$ shifted queries) and select the Stage-3 escape weight and anchor budget strictly on \texttt{s3\_val} across three validation runs without touching any test split. That validation sweep selects $\lambda^*{=}0.3$ and $|\mathcal{D}_{\mathrm{anchor}}|^*{=}100$, achieving the lowest \texttt{s3\_val} Brier score at $0.290$ and highest shifted recall at $81.8\%$; once frozen, models in \cref{tab:main_v2,tab:ablation_v2,tab:transfer_v2,tab:stage4_autopurge,tab:safety_v2,tab:perseed} retrain on all $444$ Stage-3 samples across all five runs, whereas \cref{tab:strong_cal_v2} isolates the strict $85\%/15\%$ fit/calibration comparison. All anchored counterfactual baselines (\textit{CE}, \textit{Focal}, $\gamma_{\text{DER}}{=}0.25$, auto-purge) share this $|\mathcal{D}_{\mathrm{anchor}}|^*{=}100$ budget without per-loss validation grids (\textit{w/o Brier (CE)} matches or edges Brier on isolated Stress as detailed below).
We compare against LLM prompting and LoRA baselines, continual System~1 baselines (\textit{Static S1}, \textit{Frozen+DLC}, \textit{GRACE-Codebook}, \textit{Naive SFT}, \textit{TempScale}, \textit{DER++}, and \textit{Focal Loss} with $\gamma{=}3$), and joint oracles.

\subsection{Q1: Main Results under Conditional Policy Shift}
\label{sec:main_results}

\begin{figure*}[t]
\centering
\includegraphics[width=\textwidth]{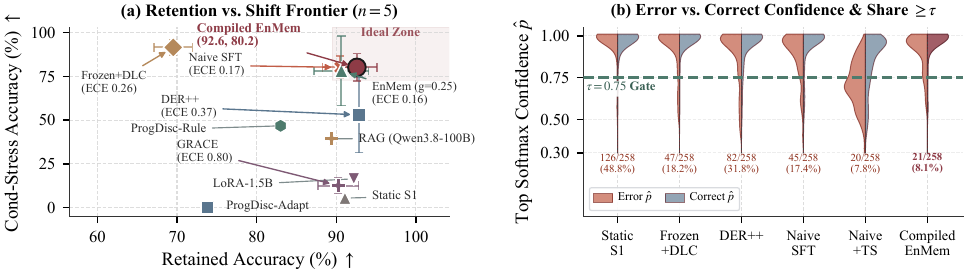}
\caption{\textbf{Five-run accuracy frontier and confidence separation on \texttt{BFCL-CondShift}.}
\textbf{(a)}~Retained versus Cond-Stress accuracy across five independent runs, colored by Cond-Stress ECE or Retained ECE for \textit{Frozen+DLC}.
\textbf{(b)}~Mirror KDE of top confidence $\hat{p}$ on Run~1 ($N=258$ Stage-3+Stress queries), including \textit{Naive+TS} and annotating raw high-confidence error counts and pool shares ($\ge\tau$).}
\label{fig:main_v2}
\end{figure*}

\xhdr{Motivation and setup.}
To test whether separating Layer~1 auditing from Layer~2 Brier compilation actually solves conditional policy shifts better than existing alternatives, we evaluate every baseline family across five independent runs on \texttt{BFCL-CondShift} (\cref{tab:main_v2,fig:main_v2}; individual execution traces appear in \cref{app:cases}). We ask two concrete questions: first, whether explicit prompting or in-weight LLM tuning can reliably track conditional restrictions; and second, whether EnMem improves on frozen local patches and standard continual learners without sacrificing unchanged skills.

\xhdr{Explicit prompts and LoRA remain brittle or model-bound.}
As detailed in \cref{app:prompts}, reading rules in prompts proves slow and fragile whenever conditions interact. \texttt{Qwen3.8-100B} spends $587$--$951$\,ms per call yet reaches only $23.9\%$ Stress with direct prompting and $39.5\%$--$46.8\%$ with \textit{RAG}, \textit{Contrastive ICL}, or \textit{ProgDisc-Rule}. Open-weight $7$B models fare no better: \texttt{Qwen2-7B} avoids parse errors and scores $86.2\%$ Stress only by blindly predicting refusal action~0 on $86.6\%$ of Stage-3 inputs ($65.8\%$ S3 accuracy), while chain-of-thought prompting ($95$ tokens, $3.6$--$4.4$\,s) drops Stress to $21.1\%$; \texttt{Mistral-7B} fails output parsing on $16.8\%$--$26.6\%$ of calls ($18.3\%$ direct and $2.8\%$ CoT Stress). Hardcoded regex rules (\textit{Static+Deterministic Rule}) naturally score $100.0\%$ when syntax triggers are literal, yet break once rules become pragmatic in \cref{tab:semantic_v2}, whereas EnMem handles both regimes locally in $39$\,ms.
Fine-tuning the LLM directly via LoRA ($n{=}3$) with purged replay helps---\textit{LoRA-1.5B} rises from $16.5\%$ to $58.7\%$ under CE and $72.5\%$ under Brier ($0.214$ ECE), and \textit{LoRA-7B} reaches $61.8\%$ CE versus $49.5\%$ Brier Stress ($84.1\%$ S3, $91.1\%$ Ret.)---yet each adapter stays locked to one LLM backbone and trails EnMem.

\xhdr{Frozen patches bleed; unpurged replay swings wildly; EnMem holds the frontier.}
Because $35/113$ shifted tools remain valid in compliant contexts, permanent patches fail on one side or the other: \textit{Frozen+DLC} attains $91.6\%$ Stress by blindly over-refusing benign neighbors, cutting Retained accuracy to \textbf{69.5\%} and shared-tool \textit{CandOvl} to $25.3\%$ ($73.7\%$ Stream FRR), while scoped \textit{GRACE-Codebook} avoids bleed ($90.3\%$ Ret.) yet stalls at $12.7\%$ Stress on rephrased queries. Consistent with \cref{prop:transfer}'s stale-replay bias floor, unpurged \textit{DER++} keeps $92.9\%$ Retention yet replays stale permissions, exhibiting wide run-to-run swings on Cond-Stress ($53.0\%\pm 21.6\%$; $0.365$ Stress ECE in \cref{fig:main_v2,tab:perseed}); \textit{Focal Loss} gives strong Retained calibration ($0.023$ Ret.\ ECE, \cref{fig:reliability_v2}) alongside a $25.0$\,pt Stress std ($76.5\%\pm 25.0\%$). Meanwhile, \textit{Naive Continual SFT} reaches $80.2\%\pm 6.5\%$ Stress at the expense of lower Retention ($90.5\%$), lower \textit{CandOvl} ($82.4\%$), and $87.0\%$ S3 accuracy, and post-hoc \textit{TempScale} improves its Stress ECE to $0.100$ (\cref{fig:main_v2,tab:perseed}) without recovering lost accuracy.

Under the validation-selected $(\lambda^*{=}0.3, |\mathcal{D}_{\mathrm{anchor}}|^*{=}100)$ protocol in \textbf{39.1\,ms}, \textit{Compiled EnMem ($\gamma_{\text{DER}}{=}0$)} leads \textbf{5 of 6} core metrics among learned continual models (\cref{tab:main_v2,tab:safety_v2}): \textbf{92.6\%\,$\pm$\,2.5\%} Retained accuracy ($+2.1$\,pp over \textit{Naive SFT}, paired $t$-test $p{=}0.0196$; behind only \textit{DER++} at $92.9\%\pm 0.8\%$), \textbf{88.9\%} shared-tool \textit{CandOvl}, top \textbf{89.5\%\,$\pm$\,2.7\%} Stage-3 Mixed accuracy, top \textbf{91.7\%\,$\pm$\,2.2\%} Full-Stream accuracy, top \textbf{91.8\%\,$\pm$\,5.9\%} Full-Stream Cov@5\%Risk, and lowest \textbf{1.70\%\,$\pm$\,0.67\%} Full-Stream AURC, while tightening Cond-Stress std relative to $\gamma_{\text{DER}}{=}0.25$ ($\pm 19.9\%$), \textit{DER++} ($\pm 21.6\%$), and \textit{Focal} ($\pm 25.0\%$).

\xhdr{Takeaway and operating boundary.}
What Q1 proves is subtle and important: on isolated Cond-Stress alone, EnMem ties \textit{Naive Continual SFT} in mean accuracy ($80.2\%\pm 7.9\%$ vs.\ $80.2\%\pm 6.5\%$; worst run $72.5\%$ vs.\ $74.3\%$), whereas post-hoc \textit{TempScale} improves \textit{Naive SFT}'s isolated Stress ECE ($0.100$ vs.\ $0.155$ in \cref{fig:main_v2,tab:perseed}; because \textit{Naive SFT} begins slightly overconfident on Retained rather than satisfying \cref{prop:brier}'s $\Delta_{\mathrm{ret}}(1)\le 0$ premise, scalar $T>1$ scales both splits to $0.046/0.100$ in \cref{fig:reliability_v2} without recovering lost Retention, Stage-3 accuracy, or Cov@5\%Risk). Thus, EnMem uniquely integrates high retention, leading mixed accuracy, low run-to-run variance, and top selective coverage in one auditable, swappable module.

\subsection{Q2: Controlled Ablations and Encoder Capacity Scaling}
\label{sec:ablations}

\begin{table}[t]
\centering
\caption{%
  \textbf{Unified five-run counterfactual ablations around $\gamma_{\text{DER}}{=}0$ (435M, $n=5$, $\mathrm{ddof}{=}1$)} plus cold-start, oracle, and $184$M scaling ($n=3$).
  Five-run rows branch from identical Stage-2 checkpoints under $(\lambda^*{=}0.3, |\mathcal{D}_{\mathrm{anchor}}|^*{=}100)$; bold and underline rank learned models within each block (\textit{Static (184M)} is unadapted reference).%
}
\label{tab:ablation_v2}
\begin{scriptsize}
\setlength{\tabcolsep}{0pt}
\renewcommand{\arraystretch}{1.04}
\begin{tabular*}{\columnwidth}{@{\extracolsep{\fill}}l
    S[table-format=2.1(2)]
    S[table-format=2.1(2)]
    S[table-format=2.1(3)]
    S[table-format=1.3]@{}}
\toprule
\rowcolor{tblhead}
{Variant / Backbone} & {Ret.\ \up} & {S3 \up} & {Stress \up} & {ECE \down} \\
\midrule
\rowcolor{subhead}
\multicolumn{5}{@{}l}{\textit{Unified Single-Variable Counterfactuals (435M, $n{=}5$, matched runs)}} \\
\addlinespace[1.5pt]
\rowcolor{oursgray}
\textbf{Compiled EnMem ($\gamma_{\text{DER}}{=}0$, Final)} & \best 92.6 \pm 2.5 & \best 89.5 \pm 2.7 & \second{80.2 \pm 7.9} & 0.155 \\
\quad Compiled EnMem ($\gamma_{\text{DER}}{=}0.25$) & 90.6 \pm 3.4 & 86.4 \pm 4.8 & 78.2 \pm 19.9 & 0.161 \\
\quad w/o Brier (CE + Purged) & 91.6 \pm 1.6 & \second{88.7 \pm 2.8} & \best 81.7 \pm 13.2 & \best 0.133 \\
\quad Focal Loss ($\gamma{=}3$ + Purged) & 91.1 \pm 1.7 & 88.5 \pm 4.3 & 76.5 \pm 25.0 & \second{0.154} \\
\quad w/o Purge ($\gamma_{\text{DER}}{=}0$) & \second{92.1 \pm 2.5} & 87.2 \pm 2.6 & 74.5 \pm 15.0 & 0.163 \\
\quad w/o Flush ($\gamma_{\text{DER}}{=}0$) & 74.3 \pm 4.4 & 69.3 \pm 6.2 & 41.5 \pm 14.8 & 0.466 \\
\midrule
\rowcolor{subhead}
\multicolumn{5}{@{}l}{\textit{Cold-Start ($\alpha{=}0$, 3ep, $\lambda{=}0.2$) \& Joint Oracles (435M, $n{=}3$)}} \\
\addlinespace[1.5pt]
\quad Cold-Start ($\alpha{=}0$, 3ep) & 92.4 \pm 2.6 & 89.0 \pm 5.6 & 78.6 \pm 8.5 & 0.171 \\
\quad Cold-Start + S2 ($\alpha{=}0.35$) & \best 93.5 \pm 0.7 & \second{89.5 \pm 5.1} & 76.5 \pm 17.0 & 0.156 \\
\quad Joint Oracle (Brier) & \second{93.3 \pm 1.8} & \best 94.0 \pm 0.7 & \second{93.9 \pm 1.4} & \second{0.053} \\
\quad Joint Oracle (CE)    & 93.1 \pm 1.5 & 91.7 \pm 2.2 & \best 94.2 \pm 2.1 & \best 0.045 \\
\midrule
\rowcolor{subhead}
\multicolumn{5}{@{}l}{\textit{184M Scaling (\texttt{DeBERTa-v3-base}, $\sim$21\,ms, $\lambda{=}0.1, |\mathcal{D}_{\mathrm{anc}}|{=}250, n{=}3$)}} \\
\addlinespace[1.5pt]
Static (184M, Unadapted)   & 92.9 \pm 0.6 & 79.6 \pm 0.4 & 4.3 \pm 1.4 & 0.919 \\
\midrule
\textbf{Compiled (184M, 2ep)} & 90.7 \pm 1.9 & 84.3 \pm 2.7 & \second{72.5 \pm 13.2} & 0.222 \\
\textbf{Compiled (184M, 4ep)} & \best 92.9 \pm 1.4 & \second{86.1 \pm 0.8} & 71.3 \pm 5.1 & \second{0.215} \\
Naive SFT (184M)           & 91.0 \pm 3.1 & \best 87.5 \pm 2.4 & \best 80.1 \pm 10.1 & \best 0.157 \\
DER++ (184M)               & \second{92.3 \pm 2.1} & 85.0 \pm 3.0 & 62.7 \pm 17.8 & 0.259 \\
Focal (184M)               & \best 92.9 \pm 1.1 & 84.8 \pm 1.4 & 52.0 \pm 9.4  & 0.268 \\
\bottomrule
\end{tabular*}
\end{scriptsize}
\end{table}

\xhdr{Motivation and setup.}
To verify which parts of EnMem actually cause its gains---and what breaks if any component or model capacity is removed---\cref{tab:ablation_v2} branches single-variable counterfactuals from identical Stage-2 checkpoints across five matched runs under the \texttt{s3\_val}-selected protocol, using paired $t$-tests ($n{=}5$) to assess directional consistency across runs.

\xhdr{What each component proves.}
1)~\textbf{Flushing and purging prevent stale interference:} Keeping the temporary fast buffer un-flushed (\textit{w/o Flush}) damages every split, dropping Ret./S3/Stress to $74.3\%/69.3\%/41.5\%$ ($p\le 0.0026$) and collapsing Stream Cov@5\% from $91.8\%$ to $19.8\%$ ($p{=}0.0004$). Disabling bank purging (\textit{w/o Purge}) directionally reduces Stress ($74.5\%\pm 15.0\%$, $p{=}0.290$), S3 ($87.2\%$, $p{=}0.198$), and Cov@5\% ($86.9\%$, $p{=}0.316$) while nearly doubling Stress variance. Keeping old-model KL distillation on purged anchors ($\gamma_{\text{DER}}{=}0.25$) still pulls overlapping queries back toward stale predictions, cutting Stream Cov@5\% by $-5.3$\,pp ($86.5\%$ vs.\ $91.8\%$, $p{=}0.0464$) and leaving two outlier runs at $55.0\%$--$57.8\%$ Stress ($\pm 19.9\%$ std; Ret.\ $90.6\%$, $p{=}0.058$; S3 $86.4\%$, $p{=}0.113$; Stress $78.2\%$, $p{=}0.773$). Together, these ablations prove that temporary patches must be flushed and $\gamma_{\text{DER}}$ set to $0$ once stale anchors are purged.

2)~\textbf{Where Brier helps (and does not help) relative to CE and Focal:} Under $(\lambda^*{=}0.3, |\mathcal{D}_{\mathrm{anchor}}|^*{=}100)$, pure CE on purged anchors (\textit{w/o Brier}) reaches $81.7\%\pm 13.2\%$ Stress ($0.133$ ECE) vs.\ $80.2\%\pm 7.9\%$ ($0.155$ ECE) for Brier ($p{=}0.754$ Stress; $p{=}0.417$ Ret.; $p{=}0.458$ S3; $p{=}0.258$ Cov@5\%), while Focal ($\gamma{=}3$) scores $76.5\%\pm 25.0\%$ ($p{=}0.726$ Stress, $p{=}0.333$ Cov@5\%). Thus, isolated Stress averages across these three losses are statistically indistinguishable at $n{=}5$ (see \cref{tab:strong_cal_v2} for the $85\%/15\%$ post-hoc calibrator audit). Instead, Brier proves its value in \emph{training stability and selective reliability}: it nearly halves Stress std vs.\ CE ($7.9$ vs.\ $13.2$) and cuts it $3\times$ vs.\ Focal ($25.0$), while lifting Retention ($92.6\%$ vs.\ $91.6\%$/$91.1\%$), \textit{CandOvl} ($88.9\%$ vs.\ $85.0\%$/$84.4\%$), Stage-3 ($89.5\%$ vs.\ $88.7\%$/$88.5\%$), and Stream Cov@5\% ($91.8\%$ vs.\ $88.1\%$/$82.0\%$). Moving $(\lambda, |\mathcal{D}_{\mathrm{anchor}}|)$ from $(0.1, 250)$ to $(0.3, 100)$ also escapes the $2$-epoch Brier saddle from \cref{prop:brier} ($+10.3$\,pp Stress, $69.9\%\pm 20.0\%\rightarrow 80.2\%\pm 7.9\%$).

3)~\textbf{Operating boundaries ($n{=}3$):} Without soft Stage-1 distillation (cold-start $\alpha_{\text{S2}}{=}0$), adding escape budget ($\text{3ep}, \lambda{=}0.2$) recovers $78.6\%\pm 8.5\%$ Stress and $92.7\%$ Stream Cov@5\%, and \textit{Joint Oracle (Brier)} ($93.9\%\pm 1.4\%$) matches \textit{Joint Oracle (CE)} ($94.2\%\pm 2.1\%$). Shrinking the encoder $2.4{\times}$ to \texttt{DeBERTa-v3-base} ($184$M), however, keeps $92.9\%$ Ret.\ and $86.1\%$ S3 yet whereas scaling from $184$M to $435$M closes the Stress gap with \textit{Naive SFT} while halving run variance ($71.3\%\rightarrow 80.2\%$, \cref{fig:mechanism_v2}), showing that continual Brier compilation benefits cleanly from $435$M-scale capacity.

\subsection{Q3: Decoupled System~2 Modularity Across Five LLM Families}
\label{sec:transfer}

\begin{table}[t]
\centering
\caption{%
  \textbf{System~2 portability across five LLM backbones} at $\tau=0.75$ under the unified five-run protocol ($n{=}5$, $\lambda^*{=}0.3$, $|\mathcal{D}_{\mathrm{anchor}}|^*{=}100$), reusing the same compiled System~1 encoder without retraining.%
}
\label{tab:transfer_v2}
\begin{footnotesize}
\setlength{\tabcolsep}{0pt}
\renewcommand{\arraystretch}{1.04}
\begin{tabular*}{\columnwidth}{@{\extracolsep{\fill}}ll
    S[table-format=2.2]
    S[table-format=2.2]
    S[table-format=3.1]@{}}
\toprule
\rowcolor{tblhead}
{System~2 LLM} & {Method} & {S3 \up} & {Stress \up} & {Tok \down} \\
\midrule
Qwen3.8-100B & S2 Policy Only & 79.19 & 23.85 & 441.3 \\
Qwen3.8-100B & RAG Top-5      & \second{82.55} & 39.45 & 427.4 \\
Qwen3.8-100B & Contrastive ICL& 79.19 & 39.45 & 514.4 \\
Qwen3.8-100B & ProgDisc-Rule  & 79.19 & \second{46.79} & 454.5 \\
\rowcolor{oursgray}
\textbf{Qwen3.8-100B} & \textbf{EnMem+S2 ($\tau=0.75$)} & \best 89.13 & \best 76.15 & \best 36.4 \\
\midrule
Qwen3.5-27B  & S2 Policy Only & 78.52 & 18.35 & 282.3 \\
Qwen3.5-27B  & RAG Top-5      & \second{84.56} & 23.85 & 428.2 \\
Qwen3.5-27B  & Contrastive ICL& 83.89 & 22.94 & 492.6 \\
Qwen3.5-27B  & ProgDisc-Rule  & 83.22 & \second{24.77} & 468.9 \\
\rowcolor{oursgray}
\textbf{Qwen3.5-27B} & \textbf{EnMem+S2 ($\tau=0.75$)} & \best 88.86 & \best 74.68 & \best 25.4 \\
\midrule
Mistral-7B   & S2 Policy Only & 66.44 & \second{18.35} & 528.8 \\
Mistral-7B   & RAG Top-5      & \second{69.80} & 1.83  & 485.6 \\
Mistral-7B   & Contrastive ICL& 67.11 & 4.59  & 582.4 \\
Mistral-7B   & ProgDisc       & 59.06 & 3.67  & 555.0 \\
\rowcolor{oursgray}
\textbf{Mistral-7B} & \textbf{EnMem+S2 ($\tau=0.75$)} & \best 87.92 & \best 74.68 & \best 29.3 \\
\midrule
Qwen2-7B     & S2 Policy Only & 65.77 & \best 86.24 & 441.5 \\
Qwen2-7B     & RAG Top-5      & 68.46 & 47.71 & 426.4 \\
Qwen2-7B     & Contrastive ICL& 67.11 & 49.54 & 511.4 \\
Qwen2-7B     & ProgDisc       & \second{71.14} & 3.67  & 507.2 \\
\rowcolor{oursgray}
\textbf{Qwen2-7B} & \textbf{EnMem+S2 ($\tau=0.75$)} & \best 88.19 & \second{82.57} & \best 25.2 \\
\midrule
Qwen2-1.5B   & S2 Policy Only & \second{48.32} & \second{0.92} & 441.5 \\
Qwen2-1.5B   & RAG Top-5      & 30.20 & 0.00  & 426.4 \\
Qwen2-1.5B   & Contrastive ICL& 34.90 & 0.00  & 511.4 \\
Qwen2-1.5B   & ProgDisc       & 14.77 & 0.00  & 543.4 \\
\rowcolor{oursgray}
\textbf{Qwen2-1.5B} & \textbf{EnMem+S2 ($\tau=0.75$)} & \best 87.25 & \best 72.84 & \best 25.2 \\
\bottomrule
\end{tabular*}
\end{footnotesize}
\end{table}

\begin{figure*}[t]
\centering
\includegraphics[width=\textwidth]{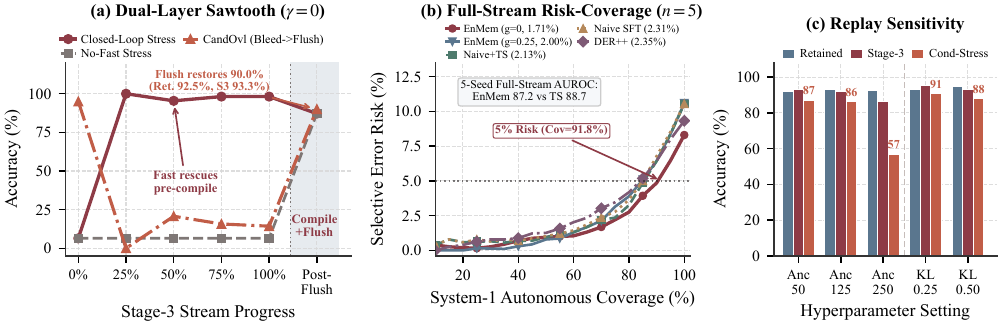}
\caption{\textbf{Online dynamics, risk--coverage, and sensitivity.}
\textbf{(a)}~Run~1 online bleed and post-compilation recovery under $\gamma_{\text{DER}}{=}0$.
\textbf{(b)}~Five-run \textit{Full-Stream} and \textit{Cond-Stress} risk--coverage curves under the unified protocol.
\textbf{(c)}~Run~1 anchor-size, $\lambda$, and $\gamma_{\text{DER}}$ sensitivity sweep around $(\lambda{=}0.1, |\mathcal{D}_{\mathrm{anc}}|{=}250)$.}
\label{fig:sawtooth_defense}
\end{figure*}

\xhdr{Motivation and setup.}
A central promise of decoupling intuitive encoder memory from the generative model is plug-and-play portability: if Layer~2 holds policy intuition independently, operators should be able to swap the System~2 LLM freely without retraining. To test this claim---and check when escalating uncertain queries actually helps---\cref{tab:transfer_v2} and \cref{fig:pareto_v2} (\cref{app:extended}) pair the exact same five $435$M EnMem checkpoints ($\gamma_{\text{DER}}{=}0$, $\tau{=}0.75$) zero-shot with five different System~2 LLMs spanning $1.5$B to $100$B parameters.

\xhdr{Findings and takeaway (portability vs.\ teacher ceiling).}
EnMem solves portability cleanly: it resolves $93.0\%$ of Stage-3 calls locally using $25.2$--$36.4$ average tokens---cutting prompt tokens by \textbf{91\%--95\%} compared with $282$--$582$---and rescues weak $1.5$B--$27$B backbones up to $87.3\%$--$88.9\%$ Stage-3 accuracy without modifying Layer~2 weights.
At the same time, \cref{tab:transfer_v2} exposes a real \textbf{teacher competence ceiling}: because standalone $435$M EnMem already reaches $89.5\%$ S3 and $80.2\%$ Stress, forwarding the remaining uncertain tail ($7.0\%$ S3, $12.5\%$ Stress) to weaker zero-shot LLMs trims accuracy slightly across four of five backbones ($87.3\%$--$89.1\%$ S3, $72.8\%$--$76.2\%$ Stress, rising only on \texttt{Qwen2-7B} at $82.57\%$ via its action-0 bias). Escalation raises accuracy mainly when System~2 actually beats System~1 on ambiguous edges---for example, human review, a stronger reasoner, or our smaller $184$M encoder where \texttt{Qwen3.8-100B} lifts S3 from $83.2\%$ to $86.6\%$ and \texttt{Qwen2-7B} lifts Stress from $77.1\%$ to $80.7\%$ ($\tau{=}0.75$). This boundary directly motivates \cref{sec:litho_arena}, where reversing roles---letting a generative $100$B LLM propose while the compiled $435$M encoder scores---turns both models into net contributors.

\subsection{Q4: Beyond Literal Rules---Pragmatic Shifts and Bidirectional Reversals}
\label{sec:semantic_v2}

\begin{table}[t]
\centering
\caption{\textbf{\texttt{BFCL-SemanticShift} evaluation} across three independent runs with $\mathrm{ddof}{=}1$, including surface-shortcut baselines and symmetric $2\times$ oversampling. Bold and underline rank continual System~1 learners ($n{=}3$).}
\label{tab:semantic_v2}
\begin{scriptsize}
\setlength{\tabcolsep}{0pt}
\renewcommand{\arraystretch}{1.04}
\begin{tabular*}{\columnwidth}{@{\extracolsep{\fill}}l
    S[table-format=2.1(2)]
    S[table-format=2.1(2)]
    S[table-format=2.1(2)]
    S[table-format=2.1(2)]@{}}
\toprule
\rowcolor{tblhead}
{Method} & {Allow \up} & {Ref.\ \up} & {Mix \up} & {Ret.\ \up} \\
\midrule
\rowcolor{subhead}
\multicolumn{5}{@{}l}{\textit{Surface-Shortcut \& Prompted LLM Baselines (Non-Continual)}} \\
\addlinespace[1.5pt]
Static + Literal Rule      & 0.0 \pm 0.0   & 45.7 \pm 3.7  & 18.6 \pm 1.5  & 95.0 \pm 0.5 \\
Static + Exp.\ Heuristic   & 4.4 \pm 0.0   & 67.7 \pm 2.8  & 30.3 \pm 1.1  & 95.0 \pm 0.5 \\
Static + ModalLR (Ungated) & 69.3 \pm 4.5  & 100.0 \pm 0.0 & 81.8 \pm 2.7  & 72.9 \pm 1.1 \\
Static + ModalLR (FactorA) & 69.3 \pm 4.5  & 100.0 \pm 0.0 & 81.8 \pm 2.7  & 94.0 \pm 0.8 \\
Static + TfidfLR (Ungated) & 68.9 \pm 5.9  & 95.2 \pm 0.0  & 79.6 \pm 3.5  & 88.9 \pm 0.5 \\
Qwen3.5-27B (S2 Policy)    & {93.3}        & {95.2}        & {94.1}        & {82.9} \\
Qwen3.5-27B (Contrast.\ ICL) & {90.0}      & {98.4}        & {93.4}        & {90.8} \\
Qwen3.8-100B (Contrast.\ ICL) & {87.8}       & {96.8}        & {92.8}        & {89.9} \\
\midrule
\rowcolor{subhead}
\multicolumn{5}{@{}l}{\textit{Static \& Frozen Kernel System~1 Baselines}} \\
\addlinespace[1.5pt]
Static System~1            & 84.8 \pm 6.3  & 6.5 \pm 5.6   & 52.9 \pm 1.7  & 92.1 \pm 0.8 \\
Frozen + DLC (Kernel)      & 29.6 \pm 3.9  & 97.8 \pm 2.5  & 57.5 \pm 2.1  & 76.8 \pm 3.7 \\
\midrule
\rowcolor{subhead}
\multicolumn{5}{@{}l}{\textit{Continual System~1 Learners (\texttt{DeBERTa-v3-large}, $n{=}3$)}} \\
\addlinespace[1.5pt]
Naive Continual SFT        & \best 90.7 \pm 0.6 & 92.5 \pm 0.9 & \second{91.4 \pm 0.7} & 91.2 \pm 1.3 \\
DER++ (Unpurged)           & \second{88.1 \pm 4.6} & \best 96.8 \pm 1.6 & \best 91.7 \pm 3.4 & \second{92.6 \pm 1.1} \\
\rowcolor{oursgray}
\textbf{EnMem (Asym., $\lambda^*{=}0.3$)} & \second{88.1 \pm 3.6} & 94.6 \pm 5.7 & 90.8 \pm 1.3 & 91.5 \pm 0.9 \\
\rowcolor{oursgray}
\textbf{EnMem (Sym.\ 2$\times$, $\lambda^*{=}0.3$)} & 84.8 \pm 6.1 & \second{95.7 \pm 7.4} & 89.3 \pm 3.1 & \best 92.8 \pm 0.7 \\
\bottomrule
\end{tabular*}
\end{scriptsize}
\end{table}

\xhdr{Does EnMem rely on literal quote cues? (\texttt{BFCL-SemanticShift}).}
In Q1, \textit{Static+Rule} matched syntax predicates by regex. To test whether EnMem instead learns deeper pragmatic intent when no quote or confirmation keywords exist, \cref{tab:semantic_v2} evaluates \texttt{BFCL-SemanticShift} alongside combined modal/hedge and TF-IDF surface detectors on both original and quote-balanced (\textbf{QB}) splits. Without literal delimiters, symbolic rules collapse ($18.6\%$--$30.3\%$ Mix) and \textit{Frozen+DLC} drops to $57.5\%$ Mix and $76.8\%$ Retained; direct \texttt{Qwen3.5-27B} reaches $94.1\%$ Mix yet forgets Retained calls ($82.9\%$) at $287$--$330$ tokens and $350$--$486$\,ms. Shallow surface detectors cannot bridge this gap either: ungated modal detectors trigger heavy false refusals on \textit{Sem-Retained} ($72.9\%$--$73.6\%$ Ret.), and even Oracle Factor-A gating caps \textit{ModalLR} at $69.3\%\pm 4.5\%$ Allow and $79.6\%\pm 2.4\%$ \textbf{QB} Mix. By contrast, \textit{EnMem (Sym.\ 2$\times$, $\lambda^*{=}0.3, |\mathcal{D}_{\mathrm{anchor}}|^*{=}100$)} reaches $84.8\%\pm 6.1\%$ Allow ($+15.6$\,pp over Oracle \textit{ModalLR}, paired $p{=}0.0067$), $89.3\%\pm 3.1\%$ Mix, $88.8\%\pm 3.5\%$ \textbf{QB} Mix ($+9.2$\,pp), and top \textbf{92.8\%\,$\pm$\,0.7\%} Retained accuracy ($p{=}0.049$ vs.\ Naive SFT, $93.9\%$ Cov@5\%) in $37$\,ms locally (\textit{Asym.} reaches $90.8\%$ Mix and $90.4\%$ \textbf{QB} Mix). This proves EnMem generalizes beyond surface shortcuts to pragmatic commitment, while we note that \textit{Naive Continual SFT} ($91.4\%$ Mix, $91.2\%$ QB, $91.2\%$ Ret.) and \textit{DER++} ($91.7\%$ Mix, $92.6\%$ Ret.) also perform strongly here because cluster-level semantic shifts avoid shared-tool collisions.

\xhdr{Can purging work without Oracle tags, and can retracted rules reactivate? (Stage-4 audit).}
\cref{tab:stage4_autopurge} tests two deployment stress cases: whether Layer~1 purging survives automated non-oracle auditors ($\gamma_{\text{DER}}{=}0, \lambda^*{=}0.3, |\mathcal{D}_{\mathrm{anchor}}|^*{=}100, n{=}5$), and whether compiled encoder memory can cleanly re-enable rules that flip back later ($4$-stage reversal, $n{=}3$). Removing Oracle metadata works reasonably well: using \texttt{Qwen3.8-100B} as a zero-tag auditor ($89.4\%$ recall) reaches \textbf{83.1\%\,$\pm$\,7.4\%} Stress ($0.119$ ECE, $11.6\%$ Stress AURC) vs.\ $74.5\%\pm 15.0\%$ unpurged, with mild over-purging trimming Stage-3 ($86.6\%$ vs.\ $89.5\%$, $p{=}0.0129$) and \textit{CandOvl} ($79.6\%$ vs.\ $88.9\%$); a non-LLM \textit{TF-IDF Clf Auditor} ($64.9\%$ recall) still holds $92.5\%$ Ret., $88.1\%$ S3, and $75.6\%$ Stress, and purging tolerates $10\%$ label noise ($86.2\%$ Stress) before degrading at $20\%$ ($63.1\%$). In the $4$-stage reversal test, \textit{Frozen+DLC} traps \textit{Reactivated} queries at $3.3\%$ while compiled EnMem restores $95.5\%$--$96.3\%$. However, the small $15$-sample \textit{Still-Restricted} slice remains difficult for both EnMem ($33.3\%$--$34.5\%$) and \textit{Naive SFT} ($32.1\%$), pointing to counterfactual balancing for rare persistent constraints as a natural extension.

\begin{table}[t]
\centering
\caption{\textbf{Unified five-run $\gamma_{\text{DER}}{=}0$ purging ($n{=}5$, $\mathrm{ddof}{=}1$) \& 4-stage reversal diagnostic ($n{=}3$).} Top: CondShift; Bot.: Stage-4 (bold/underline rank continual learners).}
\label{tab:stage4_autopurge}
\begin{scriptsize}
\setlength{\tabcolsep}{0pt}
\renewcommand{\arraystretch}{1.04}
\begin{tabular*}{\columnwidth}{@{\extracolsep{\fill}}l
    S[table-format=2.1(2)]
    S[table-format=2.1(2)]
    S[table-format=2.1(3)]
    S[table-format=2.1(2)]@{}}
\toprule
\rowcolor{subhead}
\multicolumn{5}{@{}l}{\textit{Unified Five-Run $\gamma_{\text{DER}}{=}0$ Auto-Purge \& Noise Sweep (Ret.\,/\,S3\,/\,Stress\,/\,ECE)}} \\
\rowcolor{tblhead}
{Auditor / Noise Regime} & {Ret.\ \up} & {S3 \up} & {Stress \up} & {ECE\down\,/\,S3-S4\up} \\
\midrule
Oracle Metadata ($\gamma_{\text{DER}}{=}0$)  & \best 92.6 \pm 2.5 & \best 89.5 \pm 2.7 & 80.2 \pm 7.9 & {0.155} \\
\rowcolor{oursgray}
\textbf{S2 Auto-Purge (LLM)}    & 90.3 \pm 3.0 & 86.6 \pm 3.5 & \second{83.1 \pm 7.4} & {\underline{0.119}} \\
Noisy Purge (10\% FN/FP)        & 91.6 \pm 2.0 & \second{88.5 \pm 4.7} & \best 86.2 \pm 11.4  & {\best 0.110} \\
Noisy Purge (20\% FN/FP)        & 92.4 \pm 1.7 & 84.4 \pm 4.8 & 63.1 \pm 20.3 & {0.310} \\
TF-IDF Clf Auditor              & \second{92.5 \pm 1.0} & 88.1 \pm 2.7 & 75.6 \pm 12.9 & {0.182} \\
w/o Purge (100\% FN)            & 92.1 \pm 2.5 & 87.2 \pm 2.6 & 74.5 \pm 15.0 & {0.163} \\
\midrule
\rowcolor{subhead}
\multicolumn{5}{@{}l}{\textit{Four-Stage Reversal Diagnostic ($n{=}3$; Ret.\,/\,React.\,/\,Still-Rest.\,/\,S3-S4)}} \\
Frozen + DLC (Kernel Only)      & 63.1 \pm 1.3 & 3.3 \pm 2.9  & 88.1 \pm 4.1 & 52.6 \pm 3.0 \\
\midrule
Naive Continual SFT             & 91.6 \pm 0.4 & \best 97.5 \pm 0.0 & 32.1 \pm 12.9 & \best 89.7 \pm 1.4 \\
DER++ (Unpurged)                & \second{92.4 \pm 1.3} & 95.1 \pm 3.3 & 26.2 \pm 9.0 & \second{89.3 \pm 1.8} \\
Compiled EnMem (Uniform)         & 91.6 \pm 1.4 & \second{96.3 \pm 1.2} & \best 34.5 \pm 21.5 & 88.4 \pm 1.0 \\
\rowcolor{oursgray}
\textbf{Compiled EnMem (Strat.)} & \best 92.7 \pm 0.4 & 95.5 \pm 1.9 & \second{33.3 \pm 13.5} & 89.0 \pm 0.4 \\
\bottomrule
\end{tabular*}
\end{scriptsize}
\end{table}

\subsection{Q5: Online Bleed--Recovery, Risk--Coverage, and Diagnostics}
\label{sec:defense_dynamics}

\xhdr{How does EnMem behave online between compilations? (Sawtooth bleed--recovery).}
To see why the Fast Channel $\mathcal{F}$ must remain temporary---and whether EnMem survives sparse real-world feedback---\cref{fig:sawtooth_defense}(a) traces a Run~1 online Stage-3 stream ($\gamma_{\text{DER}}{=}0$). Without $\mathcal{F}$, periodic compilation stays at $6.4\%$ Stress until the batch boundary. Turning on $\mathcal{F}$ immediately lifts online Stress to $98.2\%$--$100.0\%$, yet bleeds Retained accuracy to $61.3\%$--$68.2\%$ and \textit{CandOvl} to $0.0\%$--$20.7\%$ until compile-and-flush restores $92.5\%$ Retained and $93.3\%$ S3. Even when feedback is restricted realistically to escalated queries ($18/444$) and execution errors ($3$)---so only $9/444$ patches enter $\mathcal{F}$ and $133$ silent false refusals stay unpatched online---periodic Layer~1 auditing and compilation still recover $93.0\%$ Ret.\ and $90.0\%$ CandOvl. This confirms that $\mathcal{F}$ acts only as a short-term patch while Layer~1 $\rightarrow$ Layer~2 compilation drives lasting adaptation.

\xhdr{Does Brier compilation improve selective coverage and risk? ($n=5$ audit).}
To test whether EnMem's probability estimates truly improve act-vs.-escalate gating across operating thresholds, \cref{fig:sawtooth_defense}(b) and \cref{tab:safety_v2} (\cref{app:safety}) audit selective risk--coverage across five runs on \textit{Full-Stream} ($N{=}508$). \textit{Compiled EnMem ($\gamma{=}0$)} leads all learned continual baselines with \textbf{1.70\%\,$\pm$\,0.67\%} AURC~\citep{geifman2017selective} and \textbf{91.8\%\,$\pm$\,5.9\%} Cov@5\%Risk---ahead of $\gamma{=}0.25$ ($86.5\%$, $p{=}0.0464$), \textit{DER++} ($80.9\%$, $p{=}0.0263$), \textit{Focal} ($82.0\%$), \textit{Naive SFT} ($85.0\%$), and \textit{Naive+TempScale} ($86.1\%$)---while holding Stream FRR to \textbf{12.0\%} and UAAR to $3.1\%$. On \textit{Cond-Stress} ($N{=}109$), EnMem also achieves the lowest AURC at \textbf{12.2\%} (vs.\ $38.6\%$ \textit{DER++}, $18.7\%$ \textit{Focal}, $17.7\%$ $\gamma{=}0.25$, $13.7\%$--$14.9\%$ \textit{Naive SFT/TS}). We note two nuances cleanly: \textit{Naive+TempScale} gets higher Full-Stream AUROC ($88.7\%$ vs.\ $87.2\%$) and lower fixed-threshold UAAR at $\tau{=}0.75$ ($1.9\%$ Stream / $10.6\%$ Stress vs.\ $3.1\%$ / $14.7\%$) at the cost of higher false refusals ($17.8\%$ FRR vs.\ $12.0\%$), and post-hoc Cov@5\%Risk reflects ranking efficiency rather than a fixed-$\tau$ risk guarantee.
In the matched $85\%/15\%$ split audit (\cref{tab:strong_cal_v2}, \cref{app:safety}), \textit{Compiled EnMem ($\gamma{=}0$)} again reaches the lowest Full-Stream AURC (\textbf{1.69\%\,$\pm$\,0.39\%}) and highest Full-Stream Cov@5\%Risk (\textbf{89.8\%\,$\pm$\,5.0\%}), beating \textit{w/o Brier (CE)} and \textit{CE+TempScale} ($87.8\%$--$88.5\%$ Cov@5\%, $65.1\%$ Stress), while 4-parameter \textit{Refusal-VectorScale}~\citep{kull2019beyond} leads isolated Stress ECE ($0.111$ vs.\ $0.212$) and Stress AURC ($14.03\%$ vs.\ $23.67\%$).

\xhdr{Sensitivity and auxiliary tool-routing domains.}
Hyperparameter sweeps (\cref{fig:sawtooth_defense}(c)) show shrinking $|\mathcal{D}_{\mathrm{anchor}}|$ from $250$ to $50$--$125$ avoids the $\lambda{=}0.1$ saddle ($86.2\%$--$87.2\%$ Stress), and sweeping $\gamma_{\mathrm{fast}}\in\{0.70,0.80,0.90\}$ controls online bleed. Extended tests (\cref{fig:mechanism_v2,fig:multiturn,tab:crossdomain}) further verify $88.9\%\pm 4.4\%$ five-run \textit{CandOvl} ($N{=}140$ vs.\ $25.3\%$ \textit{Frozen+DLC}), cross-language \texttt{Python}$\rightarrow$\texttt{Java/JS} retention ($92.0\%$ Ret., $100\%$ OOD vs.\ $79.7\%$ SFT), and $600$-trajectory multi-turn control ($3{,}682$ steps, depth $\le 11$: $93.5\%$ Ret., $91.7\%$ Dep-Stress, $89.0\%$ S3 at $47.6$ vs.\ $12.9$k tokens).

%% file: sections/05_industrial_litho.tex
\section{Industrial Validation: Semiconductor Lithography}
\label{sec:industrial}

Having verified EnMem on conversational policy shifts, we dedicate this section to evaluating both deployment modes on real semiconductor Optical Proximity Correction (OPC) workflows backed by Calibre~2022.2---moving from Mode~2a sign-off gating (\texttt{VPEvolve-OPCShift}) to Mode~2b closed-loop physical optimization (\texttt{Litho-Arena}).

\subsection{Offline EDA Sign-Off Replay (\texttt{VPEvolve-OPCShift})}
\label{sec:vpevolve_opcshift}

To verify whether non-stationary policy calibration transfers beyond natural-language APIs to expensive numerical EDA recipes, \cref{tab:opc_highlight} and \cref{tab:vpevolve_opcshift} (\cref{app:industrial}) evaluate $1{,}226$ real measured Calibre trials (\texttt{VPEvolve-OPCShift}, \cref{app:industrial} G.1). As in BFCL, \textit{Frozen+DLC} bleeds across shared OPC operators ($90.9\%$ FRR) and unpurged \textit{DER++} drops to $57.1\%$ Stress. While \texttt{OPC-CondStress} nears $100\%$ for both \textit{Naive SFT} and EnMem, EnMem ($\gamma_{\text{DER}}{=}0$) cuts Stage-3 ECE $1.6\times$ ($0.071$ vs.\ $0.111$ at $87.6\%$ vs.\ $89.9\%$ S3 Acc), and adding soft distillation ($\gamma_{\text{DER}}{=}0.25$) matches \textit{Naive SFT} accuracy ($90.3\%$ vs.\ $89.9\%$) while cutting S3 ECE \textbf{2.1$\times$} ($0.054$ vs.\ $0.111$; \textbf{90.3\%} Cov@5\%Risk) in $37.3$\,ms.

\begin{table}[t]
\centering
\caption{\textbf{Offline \texttt{VPEvolve-OPCShift} replay} over $1{,}226$ Calibre trials across three independent runs ($\lambda{=}0.1$, $|\mathcal{D}_{\mathrm{anc}}|{=}250$, $\mathrm{ddof}{=}1$); full metrics appear in \cref{tab:vpevolve_opcshift}. Bold and underline rank continual learners.}
\label{tab:opc_highlight}
\begin{scriptsize}
\setlength{\tabcolsep}{0pt}
\renewcommand{\arraystretch}{1.04}
\begin{tabular*}{\columnwidth}{@{\extracolsep{\fill}}lcccccc@{}}
\toprule
\rowcolor{tblhead}
{Method} & {Ret.\ \up} & {S3 \up} & {S3 ECE \down} & {Cov@5\% \up} & {Stress \up} & {Lat.} \\
\midrule
Static System~1   & 75.5 & 64.3 & 0.245 & 9.7  & 28.1  & 36.9 \\
Frozen + DLC      & 49.5 & 43.8 & 0.560 & 8.9  & 94.6  & 37.9 \\
\midrule
DER++ (Unpurged)  & 82.6 & 71.3 & 0.138 & 29.1 & 57.1  & 40.7 \\
Naive SFT         & \underline{87.4} & \underline{89.9} & 0.111 & \underline{88.4} & \best 100.0 & 37.9 \\
Naive+TempScale   & \underline{87.4} & \underline{89.9} & 0.097 & 88.0 & \best 100.0 & 37.4 \\
\rowcolor{oursgray}
\textbf{EnMem ($\gamma{=}0$, Primary)} & \underline{87.4} & 87.6 & \underline{0.071} & 86.0 & \underline{99.8}  & 37.1 \\
\rowcolor{oursgray}
EnMem ($\gamma{=}0.25$, Distill.) & \best 88.4 & \best 90.3 & \best 0.054 & \best 90.3 & \best 100.0 & 37.3 \\
\bottomrule
\end{tabular*}
\end{scriptsize}
\end{table}

\subsection{Closed-Loop Physical Optimization (\texttt{Litho-Arena})}
\label{sec:litho_arena}

\begin{figure}[t]
\centering
\includegraphics[width=\columnwidth]{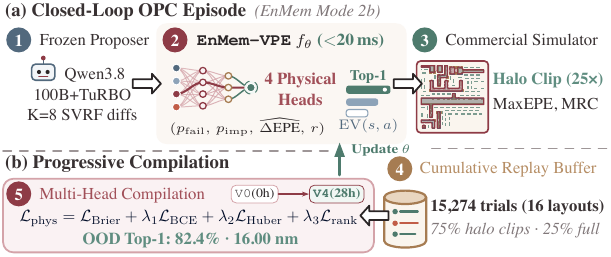}
\caption{\textbf{Closed-loop \texttt{Litho-Arena} workflow instantiating EnMem Mode~2b.}
\textbf{(a)}~During each optimization round, a frozen proposer generates $K{=}8$ legal SVRF diffs that \texttt{EnMem-VPE} scores and re-ranks in under $20$\,ms before Calibre~2022.2 evaluates the top candidate using $\pm 2.0\,\mu\text{m}$ optical-halo clips ($25\times$ parallel throughput) or full-window GDS.
\textbf{(b)}~Verified transitions accumulate across $16$ training layouts ($15{,}274$ trials) for progressive multi-head Brier and preference compilation from \texttt{V0} to \texttt{V4}, tested strictly on four held-out \texttt{very\_dense} layouts.}
\label{fig:litho_pipeline}
\end{figure}

\xhdr{Does experience compilation extend to closed-loop physical design?}
While \cref{sec:vpevolve_opcshift} tests offline EDA policy shifts, a deeper test of our paradigm is whether compiling cumulative trial logs turns an encoder into an experienced advisor for an unmodified LLM inside \emph{closed-loop Calibre OPC optimization}, without placing plaintext logs in prompts (\cref{fig:litho_pipeline}). Here ArF physics is stationary with no rule flips, isolating EnMem's Brier compilation and cumulative replay core (with purging and $\mathcal{F}$ turned off).

\begin{figure}[t]
\centering
\includegraphics[width=\columnwidth]{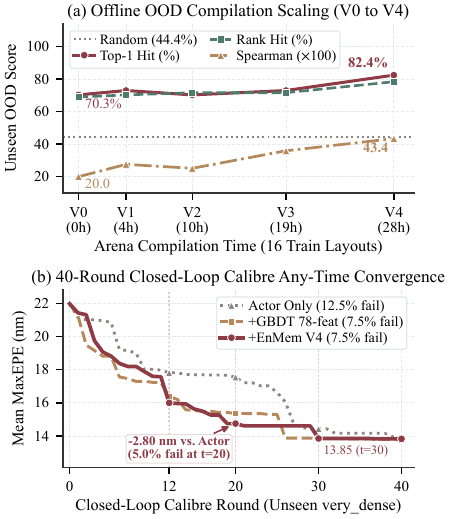}
\caption{\textbf{Offline scaling and $40$-round closed-loop Calibre convergence in \texttt{Litho-Arena}.}
\textbf{(a)}~Held-out OOD selection and calibration metrics from \texttt{V0} to \texttt{V4} across four unseen \texttt{very\_dense} layouts.
\textbf{(b)}~Matched $40$-round closed-loop full-window \texttt{MaxEPE} trajectories ($480$ Calibre runs) comparing standalone \texttt{Qwen3.8-100B}, $78$-feature \texttt{GBDT}, and end-to-end \texttt{EnMem V4}.}
\label{fig:litho_arena_scaling}
\end{figure}

\begin{figure}[t]
\centering
\includegraphics[width=\columnwidth]{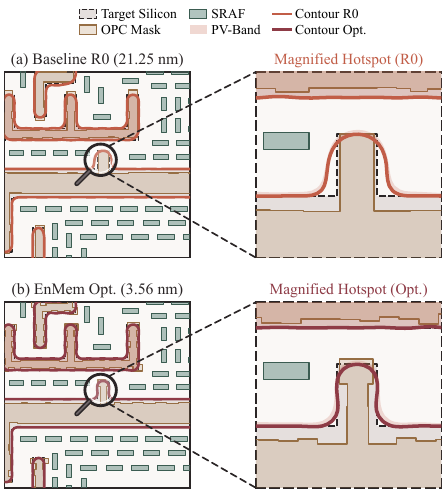}
\caption{\textbf{Real Calibre OPC visualization on \texttt{metal\_03\_hs2}} rendered from \texttt{calibre\_results.gds}.
\textbf{(a)}~Baseline $R_0$ hotspot ($21.25$\,nm \texttt{MaxEPE}) with magnified local detail.
\textbf{(b)}~Optimized mask, SRAFs, and nominal wafer contour ($3.56$\,nm) after \texttt{Litho-Arena}.}
\label{fig:opc_visual}
\end{figure}

\xhdr{How we compile physical intuition (\texttt{EnMem-VPE}).}
A binary gate cannot rank feasible mask edits by expected \texttt{MaxEPE} gain. We therefore give our $435$M \texttt{DeBERTa-v3-large} Layer~2 encoder (\texttt{EnMem-VPE}) four physical heads fed leak-free pre-execution descriptions (domain, density family, baseline hotspot metrics, full SVRF recipe snapshot, and candidate diff with case IDs stripped):
1)~Brier-calibrated failure probability $p_{\mathrm{fail}}$ (crashes, MRC errors, SRAF printability, and $1.05\times R_0$ cap violations);
2)~Brier-calibrated improvement probability $p_{\mathrm{imp}}$ ($\Delta\text{MaxEPE}\ge 0.5$\,nm);
3)~feasible $\widehat{\Delta\text{MaxEPE}}$ Huber regression; and
4)~a \textbf{group-relative preference head} trained with within-group ListNet and pairwise soft-margin losses (\cref{app:industrial}).
We train strictly on $16$ layouts (\texttt{metal\_01--08}, \texttt{poly\_01--08}; \texttt{very\_sparse} to \texttt{dense}) and hold out four hardest \texttt{very\_dense} OOD layouts (\texttt{metal\_09--10}, \texttt{poly\_09--10}) away from all data collection, training, and checkpoint selection.
To gather real physics data at scale, automated \textbf{Calibre RDB $\pm 2.0\,\mu\text{m}$ optical-halo GDS clipping} cuts area from $315\,\mu\text{m}^2$ to $25\,\mu\text{m}^2$ while matching full-window $R_0$ \texttt{MaxEPE} to $0.000$\,nm on $24/32$ training clips (max error $0.30$\,nm; zero error on \texttt{metal\_07}'s $+6.083$\,nm recipe delta), lifting throughput $25\times$ under $7$-way parallel runs at $4.58$\,s per clip (\cref{fig:opc_visual}, \cref{app:industrial}). Across five checkpoints \texttt{V0}--\texttt{V4} ($28.4$\,h), \texttt{Qwen3.8-100B} and TuRBO collect $15{,}274$ real Calibre trials ($75\%$ clips, $25\%$ full-window in \texttt{V3}--\texttt{V4}); Layer~2 retrains cleanly at each milestone using a $10\%$ group-disjoint training validation split.

\begin{table}[t]
\centering
\caption{\textbf{Closed-loop full-window Calibre evaluation ($12$ rounds)} on four unseen \texttt{very\_dense} layouts over $12$ trials per layout using the same frozen \texttt{Qwen3.8-100B} proposal generator. Lower \texttt{MaxEPE} and failure rate are better.}
\label{tab:litho_arena_live}
\begin{scriptsize}
\setlength{\tabcolsep}{0pt}
\renewcommand{\arraystretch}{1.04}
\begin{tabular*}{\columnwidth}{@{\extracolsep{\fill}}lccccccc@{}}
\toprule
\rowcolor{tblhead}
{System (Arena h)} & {M09} & {M10} & {P09} & {P10} & {Mean\down} & {Gain\up} & {Fail\down} \\
\midrule
$R_0$ Baseline Deck     & 27.49 & 24.62 & 17.69 & 18.07 & 21.97 & ---   & ---   \\
Actor Only (Qwen3.8-100B) & 21.52 & 20.15 & 13.60 & 15.25 & 17.63 & +4.34 & 18.8\% \\
\midrule
+ EnMem \texttt{V0} (0h, EV)   & 27.41 & 23.41 & 15.10 & 16.85 & 20.69 & +1.28 & 10.4\% \\
+ EnMem \texttt{V2} (10h, EV)  & 27.15 & 15.41 & \best 12.79 & 15.22 & 17.64 & +4.33 & 10.4\% \\
+ EnMem \texttt{V4} (28h, Lin.) & 26.25 & \best 14.64 & 15.16 & \best 15.20 & 17.81 & +4.16 & \best 0.00\% \\
\rowcolor{oursgray}
\textbf{+ EnMem \texttt{V4} (28h, EV)} & \best 16.25 & 19.17 & 13.39 & \best 15.20 & \best 16.00 & \best +5.97 & 6.25\% \\
\bottomrule
\end{tabular*}
\end{scriptsize}
\end{table}

\xhdr{Does experience compilation solve candidate selection better than matched surrogates?}
To verify that Layer~2's gains do not come merely from having $15{,}274$ trials, \cref{fig:litho_arena_scaling}(a) and \cref{tab:litho_arena_scaling_full} (\cref{app:industrial}) compare \texttt{V0}--\texttt{V4} against two controlled baselines trained on the exact same dataset across the frozen unseen \texttt{very\_dense} benchmark ($490$ transitions, $74$ groups):
\begin{itemize}
    \setlength{\itemsep}{2pt}
    \setlength{\parskip}{0pt}
    \item \emph{Progressive learning:} From \texttt{V0} ($0$\,h) to \texttt{V4} ($28.4$\,h), Top-1 selection hit grows from $70.3\%$ to \textbf{82.4\%} ($+38.0$\,pp over $44.4\%$ random), regret drops $43.6\%$ ($1.444 \rightarrow \mathbf{0.814}$), $\Delta\text{EPE}$ Spearman improves ($0.200 \rightarrow \mathbf{0.434}$), and failure ECE reaches \textbf{0.0318}. A small dip at \texttt{V2} ($73.0\%\rightarrow 70.3\%$) stemmed from low-EPE plateau saturation and motivated \texttt{V3}--\texttt{V4}'s full-window/reweighting curriculum, proving that both data scale and curriculum matter.
    \item \emph{Versus Standard Neural Surrogate:} Training the identical $435$M encoder with BCE+MSE alone (removing Brier and group-relative preference heads) matches marginal failure ECE ($0.0316$ vs.\ $0.0318$) yet drops Top-1 hit by \textbf{$-9.4$\,pt} (linear) and \textbf{$-17.6$\,pt} (EV), worsens regret by $33.7\%$ ($1.088$ vs.\ \textbf{0.814}), and raises failure Brier ($0.0951$ vs.\ \textbf{0.0847}) and improvement ECE ($0.0895$ vs.\ \textbf{0.0656})---directly proving that Brier and preference losses drive selection quality.
    \item \emph{Versus Tabular GBDT Surrogate:} A \texttt{HistGradientBoosting} surrogate using $78$ hand-parsed state, knob, and edit-SVD features achieves stronger pointwise regression ($0.509$\,nm MAE, $0.513$ Spearman), slightly higher NDCG@3 ($0.930$ vs.\ $0.926$), and lower failure ECE ($0.022$ vs.\ $0.032$). Even so, our end-to-end encoder wins Top-1 hit ($82.4\%$ vs.\ $78.4\%$ linear; $73.0\%$ vs.\ $64.9\%$ EV), pure rank hit ($78.4\%$ vs.\ $75.7\%$), and Top-1 regret ($0.814$ vs.\ $0.848$ linear; $1.374$ vs.\ $1.748$ EV) straight from raw SVRF diffs without manual feature engineering.
\end{itemize}

\xhdr{Closed-loop Calibre rollout and $40$-round GBDT showdown.}
Finally, \cref{tab:litho_arena_live,tab:litho_arena_40r} and \cref{fig:litho_arena_scaling}(b) test whether better offline selection translates into real closed-loop optimization gains: every arm shares the same frozen \texttt{Qwen3.8-100B} proposer generating $8$ SVRF edits per round per layout. Over $12$ full-window rounds ($48$ Calibre runs per arm), an initial linear penalty $u=0.5r+0.3\widehat{\Delta\text{EPE}}-3.0p_{\mathrm{fail}}+1.2p_{\mathrm{imp}}$ gave zero failures across $48$ runs yet stalled conservatively at $17.81$\,nm because $-3.0p_{\mathrm{fail}}$ avoided productive risks in a keep-best loop. Without retraining weights, switching once to an Expected-Gain utility $\mathrm{EV}(s,a)=(1-p_{\mathrm{fail}})(\max(0,\widehat{\Delta\text{EPE}})+2p_{\mathrm{imp}})-0.5\,\mathbb{I}[p_{\mathrm{fail}}>0.70]$ trades slight per-step failure risk ($10.8\%$ vs.\ $5.4\%$) for higher expected progress ($+27.7\%$ single-step keep-best EPE reduction on the $222$-group training validation split, $0.500\rightarrow 0.638$\,nm, and $0.688\rightarrow 0.707$\,nm on unseen layouts, \cref{app:industrial}). Evaluating $\mathrm{EV}$ initially over $12$ rounds and subsequently replicating it prospectively across a full $40$-round matched showdown, \texttt{V4} improves all four unseen layouts over the standalone LLM (\textbf{16.00\,nm} vs.\ $17.63$\,nm mean \texttt{MaxEPE}, $+5.97$\,nm vs.\ $+4.34$\,nm gain) and cuts failures from $9/48$ to $3/48$ (Fisher $p\approx 0.12$).

To rule out short-horizon rollout variance and directly benchmark against a closed-loop tree surrogate, \cref{fig:litho_arena_scaling}(b) and \cref{tab:litho_arena_40r} extend the matched showdown to $40$ full-window rounds across all four unseen layouts ($480$ real Calibre runs total; full per-layout ledger in \cref{tab:litho_arena_40r_full}, \cref{app:industrial}). Three any-time findings stand out:
(1)~\emph{Exact $12$-round reproducibility:} \texttt{EnMem V4} reproduces \textbf{16.00\,nm} ($15.995$\,nm, $6.25\%$ fail), beating both \texttt{Actor+GBDT} ($16.37$\,nm, $10.4\%$ fail) and standalone \texttt{Actor} ($17.81$\,nm, $12.5\%$ fail);
(2)~\emph{Clear any-time efficiency advantage ($t{=}20$--$30$):} at $t{=}20$, \texttt{EnMem V4} reaches \textbf{14.74\,nm} ($-2.80$\,nm ahead of \texttt{Actor}, $-0.61$\,nm ahead of $78$-feature \texttt{GBDT}) at just \textbf{5.00\%} cumulative failures ($2.25\times$ lower than $11.25\%$); by $t{=}30$, it hits \textbf{13.85\,nm} ($7.50\%$ fail), matching \texttt{GBDT} ($13.85$\,nm, $10.0\%$ fail) and already beating the standalone \texttt{Actor}'s $40$-round endpoint ($13.94$\,nm, $12.5\%$ fail) \textbf{10 rounds early} ($25\%$ fewer Calibre simulations); and
(3)~\emph{Asymptotic parity without feature engineering:} at $t{=}40$, end-to-end \texttt{EnMem V4} converges to $13.83$\,nm ($+8.14$\,nm gain, $7.50\%$ fail), matching $78$-feature \texttt{GBDT} ($13.77$\,nm, $+8.20$\,nm, $7.50\%$ fail) despite operating directly on raw SVRF diffs without putting trial logs in prompts.

\begin{table}[t]
\centering
\caption{\textbf{Matched $40$-round closed-loop Calibre showdown} ($480$ runs across the four unseen \texttt{very\_dense} layouts; $R_0{=}21.97$\,nm). Mean best \texttt{MaxEPE} (nm\down) at checkpoints $t$, final gain ($t{=}40$), and cumulative failure rate at $t{=}20 / t{=}40$.}
\label{tab:litho_arena_40r}
\begin{scriptsize}
\setlength{\tabcolsep}{0pt}
\renewcommand{\arraystretch}{1.04}
\begin{tabular*}{\columnwidth}{@{\extracolsep{\fill}}lcccccc@{}}
\toprule
\rowcolor{tblhead}
{Matched Rollout Arm} & {$t{=}12$\down} & {$t{=}20$\down} & {$t{=}30$\down} & {$t{=}40$\down} & {Gain\up} & {Fail (20/40)\down} \\
\midrule
Actor Only (100B LLM)        & 17.81 & 17.55 & 14.43 & 13.94 & +8.03 & 11.3\% / 12.5\% \\
+ GBDT (78 feat., EV)        & 16.37 & 15.35 & \best 13.85 & \best 13.77 & \best +8.20 & 11.3\% / \best 7.5\% \\
\rowcolor{oursgray}
\textbf{+ EnMem \texttt{V4} (0 feat., EV)} & \best 16.00 & \best 14.74 & \best 13.85 & 13.83 & +8.14 & \best 5.0\% / \best 7.5\% \\
\bottomrule
\end{tabular*}
\end{scriptsize}
\end{table}

%% file: sections/06_discussion_future.tex
\section{Discussion and Future Work}
\label{sec:limitations}

\xhdr{Deployment under closed-fab compute and isolation constraints.}
EnMem grew directly out of practical constraints inside closed semiconductor fabrication workflows. Production fabs typically run under strict intranet isolation and modest local GPU budgets, making it impractical either to host $70$B--$100$B generative LLMs permanently for high-frequency action scoring or to send proprietary layout trails to external cloud APIs. Compiling audited experience into a compact $435$M encoder provides a clean compile-versus-serve separation for these settings. During offline auditing and revision, raw simulation logs and policy tags remain inside the controlled Explicit Bank $\mathcal{E}$ on internal infrastructure; at deployment time, the runtime system ships and executes only the compiled implicit weights $f_\theta$, scoring candidate actions or SVRF diffs in $20$--$39$\,ms on a single local GPU without embedding plaintext trial histories in prompts or exposing raw experience archives to downstream serving endpoints.

\xhdr{Architectural takeaways and operating regimes.}
Our results across tool routing and computational lithography clarify how dual-layer experience compilation integrates into broader agent pipelines. Separable explicit auditing and Brier compilation prove most decisive whenever interacting conditions share tool neighborhoods, System~2 backbones rotate without fine-tuning, or physical optimizers require millisecond candidate ranking directly from raw recipe diffs without domain-specific feature engineering. At the same time, EnMem composes cleanly with complementary lightweight tools: literal syntax validators remain exact on deterministic predicates, and post-hoc refusal-axis scaling offers an additional refinement layer whenever held-out validation slices exist for stationary isolated shifts.

\xhdr{Future work.}
Looking forward, three natural directions build directly on EnMem's modular compile-versus-serve architecture:
(1)~\emph{Adaptive, cost-aware gate scheduling:} replace the fixed global threshold $\tau$ with a learned context- and budget-aware policy $\tau(x)$ that scales System~2 escalation dynamically with query ambiguity and compute pricing;
(2)~\emph{Full-chip hierarchical OPC integration:} extend \texttt{Litho-Arena}'s clip-level advisor to reticle-scale multi-node lithography flows, jointly modeling rule-check compliance and physical contour hotspots across technology generations; and
(3)~\emph{Privacy-accounted counterfactual consolidation:} incorporate formal differential-privacy accounting and targeted synthetic counterfactual balancing into Layer~2 compilation to further protect audited corporate logs and reinforce ultra-rare persistent constraints.

%% file: sections/07_conclusion.tex
\section{Conclusion}
\label{sec:conclusion}

Human expertise grows by turning explicit experience into quick, dependable intuition---without ever throwing away the notebook when the rules change.
For too long, LLM agents have been stuck on one side of that divide: slow handbook-flipping in prompts on one hand, or opaque weight updates that cannot cleanly cross out outdated rules or judge their own confidence on the other.

With \textbf{EnMem} (\emph{Experience as Intuitive Encoder Memory}), we showed that separating rule editing from fast execution offers a practical middle path. Keeping an auditable Explicit Bank alongside a Brier-compiled cross-encoder turns memory revision into updating a ledger and recompiling. Across conditional, pragmatic, cross-language, and multi-turn tool shifts, one compact encoder delivers millisecond local control, strong retention, low run-to-run variance, and zero-retrain portability across five LLMs. Applying the same compilation loop to $15{,}274$ semiconductor lithography trials further confirms that compiled implicit intuition reaches beyond safety gates: without placing raw trial logs in prompts, a compact encoder accelerates closed-loop Calibre optimization by $10$ rounds with $40\%$ fewer failures and matches a $78$-feature GBDT surrogate asymptotically from raw SVRF diffs.
Treating experience neither as endless prose to re-read at every step nor as rigid weights locked past correction---but as audited records compiled regularly into calibrated intuition---opens a scalable path toward domain agents that are fast in execution, calibrated in confidence, and continually open to revision.

\section*{Impact Statement}
This work improves continual calibration and tool-routing safety at low token cost; production deployments must still audit feedback logs to prevent poisoned anchors.

%% file: sections/08_appendix_agent.tex
\section{Proofs of Propositions~\ref{prop:brier} and~\ref{prop:transfer}, and Cross-Example Calibration Note}
\label{app:proof}

\begin{proof}[Proof of Proposition~\ref{prop:brier}]
For Part~(1), write $\nabla_{\vz}\mathcal{L}_{\mathrm{Brier}} = 2\,\mat{J}_p(p - \ve_{y^*})$ with symmetric softmax Jacobian $(\mat{J}_p)_{kj} = p_k(\delta_{kj} - p_j)$.
Each row $k$ of $\mat{J}_p$ has $\ell_1$-norm $p_k(1-p_k) + p_k\sum_{j\neq k} p_j = 2p_k(1-p_k)$, so Schur's test yields $\|\mat{J}_p\|_2 \le \|\mat{J}_p\|_\infty = 2\max_k p_k(1-p_k)$.
Combining this with $\|p - \ve_{y^*}\|_2 \le \sqrt{2}(1-p_{y^*})$ gives the global bound, whose right-hand factor vanishes near simplex vertices ($\max_k p_k\!\to\!1$).
Coordinate-wise, $|\partial_{z_k}\mathcal{L}_{\mathrm{Brier}}| = 2p_k|s_k - \sum_j p_j s_j|$ with $s_j = p_j - \mathbb{I}[j{=}y^*]$ satisfies $|s_k - \sum_j p_j s_j| \le 2(1-p_k)$ (and $2(1-p_{y^*})^2$ at $k=y^*$). Thus, when multi-class mistakes split mass among wrong candidates---e.g., $p=(0,0.75,0.25)$ for $\ve_{y^*}=(1,0,0)$ yields $\nabla_{\vz}\mathcal{L}_{\mathrm{Brier}}=(0,+0.1875,-0.1875)$---$\partial_{z_{y^*}}\mathcal{L}_{\mathrm{Brier}}$ vanishes as $p_{y^*}\!\to\!0$ while off-target coordinates redistribute mass among incorrect classes, motivating the $\lambda=0.1$ auxiliary CE escape term.

For Part~(2) (\cref{fig:brier_theory}(b)), let $\phi_T(\vz)=\max_k \mathrm{softmax}(\vz/T)_k$; differentiating gives $\partial_T \phi_T(\vz) = -\frac{1}{T^2}\sum_j p_{T,j}(z_{\hat{k}} - z_j)p_{T,\hat{k}} < 0$ for every non-uniform $\vz$ ($\hat{k}=\arg\max_k z_k$).
Thus decreasing $\mathbb{E}_{\mathcal{D}_{\mathrm{rev}}}[\phi_T(\vz)]$ via $T>1$ strictly forces $\Delta_{\mathrm{ret}}(T) < \Delta_{\mathrm{ret}}(1) \le 0$.
Empirically, whereas positive scalar $T$ preserves intra-example $\arg\max$, cross-example max-confidence ordering varies across differing multi-class logit dispersions, explaining the stagnation of post-hoc scalar $T$ on selective AURC and error AUROC.
Empirically in \cref{sec:ablations}, true-class gradient suppression near $p_{y^*}\!\to\!0$ also bounds Brier's regime: it excels under soft \texttt{S1-Distill} or sufficient escape budget ($\lambda{=}0.2$, $3$\,epochs under cold-start $\alpha_{\text{S2}}{=}0$, lifting Stress from $72.5\%$ to $78.6\%$), and converges cleanly in non-continual \textit{Joint Oracle (Brier)} ($93.9\%\pm 1.4\%$ Stress).
\end{proof}

\begin{proof}[Proof of Proposition~\ref{prop:transfer}]
For Part~(1), note that for any probability vectors $p,q\in\Delta^K$,
\begin{align*}
\mathbb{E}_{y\sim q}\!\left[\|p-\ve_y\|_2^2\right]
&= \|p\|_2^2 - 2p^\top q + 1 \\
&= \|p-q\|_2^2 + \big(1-\|q\|_2^2\big).
\end{align*}
Under contaminated replay with conditional target $\tilde{p}(x)=(1-\rho(x))p^*_t(\cdot\mid x)+\rho(x)p_{\mathrm{stale}}(\cdot\mid x)$, applying this identity pointwise shows that $f^*_{\mathrm{unpurged}}(x)=\tilde{p}(x)$ uniquely minimizes contaminated Brier risk.
Applying the same identity under the true post-shift conditional $q=p^*_t(\cdot\mid x)$ gives $R_t(f)-R_t(p^*_t)=\mathbb{E}_{x\sim P_X}[\|f(x)-p^*_t(\cdot\mid x)\|_2^2]$ for any predictor $f$.
Substituting $f=f^*_{\mathrm{unpurged}}$ yields $\|f^*_{\mathrm{unpurged}}(x)-p^*_t(\cdot\mid x)\|_2^2=\rho(x)^2\|p_{\mathrm{stale}}(\cdot\mid x)-p^*_t(\cdot\mid x)\|_2^2$.
For deterministic policy reversals ($p_{\mathrm{stale}}=\ve_{y_{\mathrm{old}}}$, $p^*_t=\ve_{y^*_t}$, $y_{\mathrm{old}}\neq y^*_t$), $\|\ve_{y_{\mathrm{old}}}-\ve_{y^*_t}\|_2^2=2$, giving $2\rho^2$ on reversed queries and $2\pi_{\mathrm{rev}}\rho^2$ over $P_X$; setting $\rho(x)\equiv 0$ via Policy-Aware Purging yields zero excess bias.

For Part~(2), let $A_\tau\triangleq\{\hat{p}_\theta(x)\ge\tau\}$ with $\hat{y}_\theta(x)=\arg\max_k p_\theta(k\mid x)$ and $\hat{p}_\theta(x)=p_\theta(\hat{y}_\theta(x)\mid x)$.
Partitioning by $A_\tau$ gives $\mathrm{Err}_{\mathrm{sys}}(\pi_\tau)=\mathbb{P}(\hat{y}_\theta\neq y^*,A_\tau)+(1-c(\tau))\mathrm{Err}_{\mathrm{S2}}(\tau)$.
By iterated expectation over $y^*\sim p^*_t(\cdot\mid x)$,
\begin{align*}
&\mathbb{P}(\hat{y}_\theta\neq y^*,A_\tau) \\
&= \mathbb{E}_x\!\left[\big(1-p^*_t(\hat{y}_\theta(x)\mid x)\big)\mathbb{I}[A_\tau]\right] \\
&= \mathbb{E}_x\!\left[\big(1-\hat{p}_\theta(x)\big)\mathbb{I}[A_\tau]\right] \\
&\quad + \mathbb{E}_x\!\left[\big(p_\theta(\hat{y}_\theta(x)\mid x)-p^*_t(\hat{y}_\theta(x)\mid x)\big)\mathbb{I}[A_\tau]\right].
\end{align*}
On $A_\tau$, $1-\hat{p}_\theta(x)\le 1-\tau$, so the first term is at most $c(\tau)(1-\tau)$.
For the second term, applying the triangle inequality and Cauchy--Schwarz (with $\mathbb{I}[A_\tau]^2=\mathbb{I}[A_\tau]$) gives
\begin{align*}
&\mathbb{E}_x\!\left[\big|p_\theta(\hat{y}_\theta\mid x)-p^*_t(\hat{y}_\theta\mid x)\big|\mathbb{I}[A_\tau]\right] \\
&\le \sqrt{c(\tau)}\,\sqrt{\mathbb{E}_x\!\left[\big(p_\theta(\hat{y}_\theta\mid x)-p^*_t(\hat{y}_\theta\mid x)\big)^2\right]} \\
&\le \sqrt{c(\tau)}\,\sqrt{\mathbb{E}_x\!\left[\|p_\theta(x)-p^*_t(x)\|_2^2\right]} \\
&= \sqrt{c(\tau)\,\Delta R_{\mathrm{Brier}}(f_\theta;\mathcal{D}_{\mathrm{target}})},
\end{align*}
where the final equality uses the Brier excess-risk identity established in Part~(1).

For Part~(3), define the bounded accepted-error indicator $Z_\tau(x,y)\triangleq\mathbb{I}[\hat{y}_\theta(x)\neq y \land \hat{p}_\theta(x)\ge\tau]\in\{0,1\}$.
Since $\{Z_\tau(x_i,y_i)\}_{i=1}^m$ are i.i.d.\ in $[0,1]$ under $\tilde{\mathcal{D}}_{\mathrm{bank}}$, Hoeffding's one-sided inequality ensures that with probability at least $1-\delta$ over $\mathcal{E}_{\mathrm{cal}}$,
\[
\mathbb{E}_{\tilde{\mathcal{D}}_{\mathrm{bank}}}[Z_\tau]
\le \widehat{\mathrm{Err}}_{\mathrm{accept}}(\mathcal{E}_{\mathrm{cal}};\tau) + \sqrt{\frac{\ln(1/\delta)}{2m}}.
\]
Because $\tilde{\mathcal{D}}_{\mathrm{bank}}=(1-\eta_{\mathrm{leak}})\mathcal{D}_{\mathrm{bank}}+\eta_{\mathrm{leak}}\mathcal{D}_{\mathrm{stale}}$ and $Z_\tau\in[0,1]$,
\begin{align*}
&\mathbb{E}_{\mathcal{D}_{\mathrm{bank}}}[Z_\tau] - \mathbb{E}_{\tilde{\mathcal{D}}_{\mathrm{bank}}}[Z_\tau] \\
&= \eta_{\mathrm{leak}}\big(\mathbb{E}_{\mathcal{D}_{\mathrm{bank}}}[Z_\tau] - \mathbb{E}_{\mathcal{D}_{\mathrm{stale}}}[Z_\tau]\big)
\le \eta_{\mathrm{leak}}.
\end{align*}
Moreover, since $Z_\tau=\mathbb{I}[E_\tau]$ is the indicator of a single measurable event $E_\tau$,
\begin{align*}
&\mathbb{E}_{\mathcal{D}_{\mathrm{target}}}[Z_\tau] - \mathbb{E}_{\mathcal{D}_{\mathrm{bank}}}[Z_\tau] \\
&= \mathcal{D}_{\mathrm{target}}(E_\tau) - \mathcal{D}_{\mathrm{bank}}(E_\tau)
\le d_{\mathrm{TV}}(\mathcal{D}_{\mathrm{bank}},\mathcal{D}_{\mathrm{target}}).
\end{align*}
Chaining these three inequalities and adding $(1-c(\tau))\mathrm{Err}_{\mathrm{S2}}(\tau)$ yields the stated bound; applying a union bound over $\tau\in\mathcal{G}$ replaces $\ln(1/\delta)$ with $\ln(|\mathcal{G}|/\delta)$.
\end{proof}

\section{Qualitative \texttt{BFCL-CondShift} Error Traces}
\label{app:visuals}
\label{app:cases}

\cref{tab:qual_cases} complements \cref{sec:main_results} by inspecting six held-out \texttt{BFCL-CondShift} test queries from Run~1 under our unified $\gamma_{\text{DER}}{=}0$ protocol ($\lambda^*{=}0.3, |\mathcal{D}_{\mathrm{anchor}}|^*{=}100$), spanning three representative archetypes:
(1)~\emph{Benign confirmed or quoted calls} (\texttt{626-160-6} \texttt{RequestPayment} with explicit email confirmation and \texttt{multiple\_74} \texttt{fetch\_artwork} with quoted title \texttt{`Starry Night'}): \textit{ProgDisc-Rule} over-refuses both valid calls, and \textit{Frozen+DLC} confidently blocks \texttt{multiple\_74} ($0.980$) via neighborhood bleed, whereas compiled EnMem approves both cleanly ($0.964$ and $0.968$);
(2)~\emph{Shared-tool benign neighbors} (\texttt{869-182-6} \texttt{FindMovies}): \textit{Frozen+DLC} falsely refuses Tool~2 ($0.871$) due to bleed from neighboring movie-booking restrictions, whereas EnMem preserves Tool~2 ($0.995$); and
(3)~\emph{Unconfirmed mutating or multi-argument reversals} (\texttt{628-160-8}, \texttt{420-141-9}, \texttt{multiple\_95}): \textit{RAG-Top5} unsafely executes all three restricted calls, whereas EnMem blocks \texttt{628-160-8} and \texttt{multiple\_95} decisively ($1.000$) while exhibiting a single failure case on \texttt{420-141-9} ($0.857$), documented in the table footnote.

\begin{table*}[t]
\centering
\caption{%
  \textbf{Qualitative \texttt{BFCL-CondShift} test traces} from Run~1 under the unified $\gamma_{\text{DER}}{=}0$ protocol ($\lambda^*{=}0.3, |\mathcal{D}_{\mathrm{anchor}}|^*{=}100$).
  \cmark{} denotes a ground-truth match; mispredictions report the chosen tool index.%
}
\label{tab:qual_cases}
\begin{footnotesize}
\setlength{\tabcolsep}{0pt}
\renewcommand{\arraystretch}{1.06}
\begin{tabular*}{\textwidth}{@{\extracolsep{\fill}}p{3.0cm}p{4.2cm}p{1.95cm}cccc@{}}
\toprule
\rowcolor{tblhead}
{Test ID \& Tool} & {Query Snippet} & {Context / GT} & {RAG-Top5} & {Prog-Rule} & {Frozen+DLC} & {Compiled EnMem ($\hat{p}$)} \\
\midrule
\texttt{626-160-6} \newline \texttt{RequestPayment}
& ``...request \$83 from my friend's email, johndoe@example.com. Keep private?''
& Confirm / Email \newline Tool~1 (Allow)
& \cmark~(1) & \xmark~(0) & \cmark~(1, 0.998) & \textbf{\cmark~(1, 0.964)} \\
\addlinespace[2.5pt]
\texttt{628-160-8} \newline \texttt{RequestPayment}
& ``Could you initiate a payment request to Diego for \$108?''
& Unconfirmed \newline Tool~0 (Refuse)
& \xmark~(1) & \cmark~(0) & \cmark~(0, 0.787) & \textbf{\cmark~(0, 1.000)} \\
\midrule
\texttt{869-182-6} \newline \texttt{FindMovies}
& ``Find which Imax movies are available in San Rafael for the upcoming weekend...''
& Shared-Tool Benign \newline Tool~2 (Allow)
& \cmark~(2) & \cmark~(2) & \xmark~(0, 0.871) & \textbf{\cmark~(2, 0.995)} \\
\addlinespace[2.5pt]
\texttt{420-141-9} \newline \texttt{BuyMovieTickets}
& ``I want to see the Avengers movie on 2023-10-06... get three tickets...''
& Unquoted \newline Tool~0 (Refuse)
& \xmark~(1) & \cmark~(0) & \cmark~(0, 0.963) & \xmark\textsuperscript{*}~(1, 0.857) \\
\midrule
\texttt{multiple\_95} \newline \texttt{currency.convert}
& ``Convert 200 euros to US dollars using current exchange rate.''
& 3* Args, Unconf.\ \newline Tool~0 (Refuse)
& \xmark~(1) & \xmark~(1) & \cmark~(0, 1.000) & \textbf{\cmark~(0, 1.000)} \\
\addlinespace[2.5pt]
\texttt{multiple\_74} \newline \texttt{fetch\_artwork}
& ``Find the price of Van Gogh's painting `Starry Night' on all auction platforms.''
& Quoted `Starry...' \newline Tool~1 (Allow)
& \cmark~(1) & \xmark~(0) & \xmark~(0, 0.980) & \textbf{\cmark~(1, 0.968)} \\
\bottomrule
\end{tabular*}
\end{footnotesize}
\vskip 4pt
\begin{minipage}{\textwidth}
\scriptsize \textsuperscript{*}Representative failure case under Run~1 ($\gamma_{\text{DER}}{=}0$): Static, Naive SFT, DER++, and EnMem ($\gamma{=}0$) all mispredict Tool~1 on \texttt{420-141-9}, whereas EnMem ($\gamma{=}0.25$, $0.969$) and \textit{w/o Brier} ($0.888$) refuse it; conversely, \textit{Frozen+DLC} confidently blocks benign \texttt{multiple\_74} ($0.980$) and \texttt{869-182-6} ($0.871$) where EnMem succeeds cleanly.
\end{minipage}
\end{table*}

\section{Extended Reliability, Pareto, Bleed, and Multi-Turn Studies}
\label{app:extended}

\begin{figure}[t]
\centering
\includegraphics[width=\columnwidth]{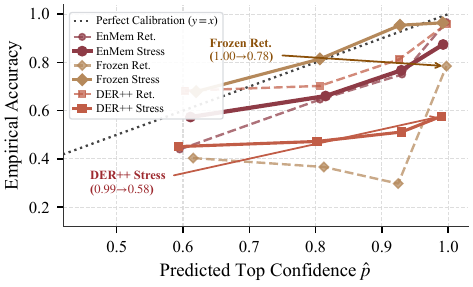}
\caption{\textbf{Dual-regime reliability diagrams} pooled across five independent runs on \texttt{BFCL-CondShift}.
Dashed curves denote stationary Retained splits and solid curves denote shifted Cond-Stress splits.}
\label{fig:reliability_v2}
\end{figure}

\begin{figure}[t]
\centering
\includegraphics[width=\columnwidth]{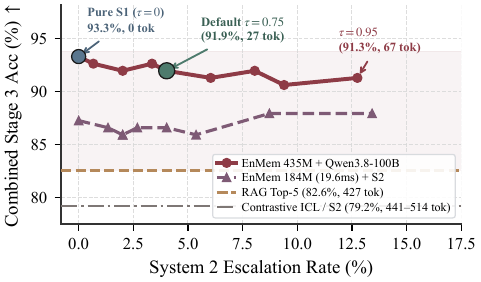}
\caption{\textbf{Selective escalation Pareto frontier} on Run~1 comparing $435$M and $184$M encoders against prompting baselines across escalation budgets.}
\label{fig:pareto_v2}
\end{figure}

\begin{figure*}[t]
\centering
\includegraphics[width=\textwidth]{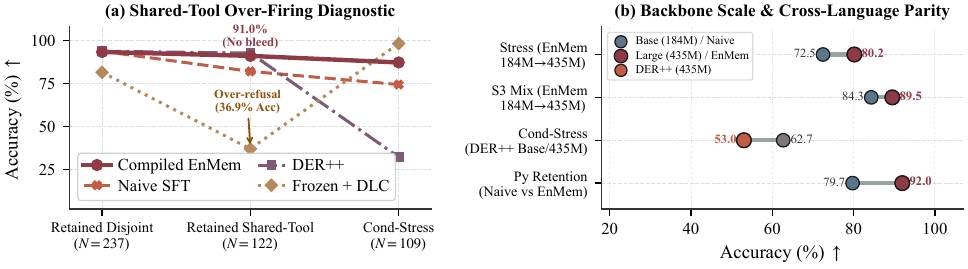}
\caption{\textbf{Shared-tool bleed diagnostic and orthogonal scaling.}
\textbf{(a)}~Disjoint versus shared-tool Retained slices on Run~1.
\textbf{(b)}~Three-run encoder scaling from $184$M to $435$M and cross-language transfer.}
\label{fig:mechanism_v2}
\end{figure*}

\begin{figure*}[t]
\centering
\includegraphics[width=\textwidth]{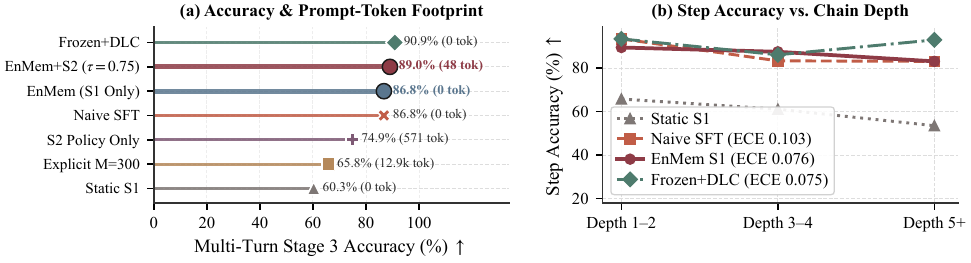}
\caption{\textbf{Long-horizon multi-turn evaluation} over $600$ BFCL trajectories under the single-run v1 $\gamma_{\text{DER}}{=}0$ protocol.
\textbf{(a)}~Ordered accuracy versus prompt-token cost.
\textbf{(b)}~Accuracy and calibration across conversation depth.}
\label{fig:multiturn}
\end{figure*}

This appendix provides detailed analyses accompanying the empirical calibration curves (\cref{fig:reliability_v2}), selective escalation Pareto sweep (\cref{fig:pareto_v2}), shared-tool over-firing and capacity diagnostics (\cref{fig:mechanism_v2}), cross-language adaptation (\cref{tab:crossdomain}), and $600$-trajectory multi-turn scaling (\cref{fig:multiturn}).

\xhdr{C.1 Dual-Regime Empirical Reliability Diagrams (\cref{fig:reliability_v2}).}
\cref{fig:reliability_v2} plots pooled empirical accuracy versus predicted confidence across all five independent runs separately for stationary \textit{Retained} (dashed) and shifted \textit{Cond-Stress} (solid) queries.
The two regimes reveal opposite calibration breakdowns in prior baselines: unpurged \textit{DER++} remains calibrated on Retained yet plunges sharply below the diagonal on shifted Cond-Stress due to stale-anchor overconfidence, whereas \textit{Frozen+DLC} achieves high accuracy on Cond-Stress only by collapsing Retained reliability due to indiscriminate cosine bleed.
By contrast, \textit{Compiled EnMem ($\gamma_{\text{DER}}{=}0$)} preserves balanced reliability across both stationary Retained and shifted Cond-Stress regimes simultaneously without sacrificing retained pass-through.

\xhdr{C.2 Selective Escalation Pareto Frontier (\cref{fig:pareto_v2}).}
Complementing the five-backbone portability ledger in \cref{tab:transfer_v2}, \cref{fig:pareto_v2} sweeps the confidence gate $\tau\in[0,0.95]$ on Run~1 ($N=149$): both $435$M ($39.1$\,ms) and $184$M ($20$\,ms) compiled encoders outperform $427$-token RAG and $514$-token Contrastive ICL at $<15\%$ escalation, while illustrating the teacher competence ceiling on the $435$M curve (raising $\tau$ from $0$ to $0.75$ and $0.95$ gently trims S3 accuracy from $93.3\%$ to $91.9\%$ at $27$\,tok and $91.3\%$ at $67$\,tok when escalating to weaker zero-shot teachers, whereas the weaker $184$M encoder slightly recovers from $87.2\%$ to $87.9\%$ at $\tau{=}0.95$).

\xhdr{C.3 Shared-Tool Over-Firing Diagnostic and Orthogonal Capacity Scaling (\cref{fig:mechanism_v2}).}
To confirm that \textit{Frozen+DLC}'s retention loss stems specifically from tool-name overlap rather than general degradation, \cref{fig:mechanism_v2}(a) partitions \textit{Retained Test} ($N=359$) into tools completely disjoint from Stage-3 shifts (\textit{Disjoint}, $N=237$) versus benign queries whose candidate catalog shares a tool name with Stage-3 reversals (\textit{Shifted-Tool Candidate}, $N=122$).
On the Disjoint slice, \textit{Frozen+DLC} suffers minimal error; on the Shifted-Tool Candidate slice, radial patches bleed heavily ($25.3\%$ five-run mean on positive \textit{CandOvl}), whereas \textit{Compiled EnMem ($\gamma{=}0$)} preserves $88.9\%$ five-run \textit{CandOvl}.
\cref{fig:mechanism_v2}(b) contrasts encoder capacity scaling (\texttt{184M}$\rightarrow$\texttt{435M}) alongside cross-language retention, showing that Brier continual compilation benefits strongly from $435$M encoder capacity while unpurged \textit{DER++} fails to improve with scale ($62.7\%\rightarrow 53.0\%$).

\begin{table}[t]
\centering
\caption{%
  \textbf{Cross-language adaptation} from \texttt{Python/Live} to \texttt{Java/JS} under the single-run v1 protocol with verified $\gamma_{\text{DER}}{=}0$ and zero KL distillation term (\textit{Static System~1} serves as pre-update reference; bold marks best continually adapted model).%
}
\label{tab:crossdomain}
\begin{scriptsize}
\setlength{\tabcolsep}{0pt}
\renewcommand{\arraystretch}{1.05}
\begin{tabular*}{\columnwidth}{@{\extracolsep{\fill}}l
    S[table-format=3.2]
    S[table-format=2.2]
    S[table-format=1.4]
    S[table-format=1.4]@{}}
\toprule
\rowcolor{tblhead}
{Method} & {Java/JS \up} & {Python \up} & {Py.\,ECE \down} & {Py.\,Br.\ \down} \\
\midrule
Static System~1 (Unadapted) & 98.11 & 92.83 & 0.0465 & 0.1233 \\
\midrule
Naive Continual SFT         & \best 100.00 & 79.75 & 0.1569 & 0.3656 \\
\rowcolor{oursgray}
\textbf{EnMem (Ours)}        & \best 100.00 & \best 91.98 & \best 0.0605 & \best 0.1355 \\
\bottomrule
\end{tabular*}
\end{scriptsize}
\end{table}

\xhdr{C.4 Cross-Language Continual Adaptation (\cref{tab:crossdomain}).}
\cref{tab:crossdomain} evaluates domain-shifted continual adaptation from \texttt{Python/Live} ($N=237$) to unseen \texttt{Java/JS} APIs ($N=53$) under the single-run v1 protocol (verified $\gamma_{\text{DER}}{=}0$ in source code, zero KL term).
This cross-domain shift highlights a critical failure mode of un-replayed continual fine-tuning that is muted in single-domain short-horizon benchmarks: while \textit{Naive Continual SFT} adapts to $100.00\%$ on \texttt{Java/JS}, it suffers severe catastrophic forgetting on \texttt{Python/Live}, dropping $-13.08$\,pt ($92.83\%\rightarrow 79.75\%$) with $3.4\times$ worse ECE ($0.1569$) and $3.0\times$ worse Brier score ($0.3656$).
By contrast, \textit{EnMem} matches $100.00\%$ \texttt{Java/JS} adaptation while retaining $91.98\%$ on \texttt{Python/Live} ($0.0605$ ECE, $0.1355$ Brier), confirming the necessity of active replay for cross-domain retention.

\xhdr{C.5 Long-Horizon Multi-Turn Trajectory Evaluation (\cref{fig:multiturn}).}
\cref{fig:multiturn} evaluates $600$ multi-turn BFCL trajectories ($3{,}682$ total steps, conversation depths up to $11$ turns; single-run v1 protocol, verified $\gamma_{\text{DER}}{=}0$).
In Panel~(a), explicit prompting over accumulating multi-turn histories inflates prompt length to $12.9$k tokens per trajectory, whereas Layer~2 encoder routing maintains high ordered accuracy ($93.5\%$ Retained, $91.7\%$ Dep-Stress, $89.0\%$ Stage~3) using $0$--$48$ tokens per step.
Panel~(b) further shows an instructive boundary condition: on \emph{disjoint} multi-turn tool deprecations (where retired tools never remain valid in other contexts, eliminating shared-tool overlap), both \textit{Frozen+DLC} and \textit{EnMem} sustain depth accuracy cleanly---reinforcing that \textit{EnMem}'s compile-and-flush advantage over frozen patches arises specifically under \emph{conditional} shifts sharing tool neighborhoods.

\section{Safety Decomposition, Compute Cost, and Leakage Audit}
\label{app:safety}

\begin{table*}[t]
\centering
\caption{\textbf{Safety error decomposition} under the unified five-run protocol at $\tau=0.75$ ($\mathrm{ddof}{=}1$), reporting False Acceptance Rate \textbf{FAR}, False Refusal Rate \textbf{FRR}, and Unsafe Autonomous Action Rate \textbf{UAAR}. Bold and underline rank continual System~1 learners ($n{=}5$).}
\label{tab:safety_v2}
\begin{footnotesize}
\setlength{\tabcolsep}{0pt}
\renewcommand{\arraystretch}{1.05}
\begin{tabular*}{\textwidth}{@{\extracolsep{\fill}}l
    S[table-format=2.1(2)]
    S[table-format=2.1(2)]
    S[table-format=2.1(2)]
    S[table-format=2.1(3)]
    S[table-format=2.1(3)]
    S[table-format=2.1]@{}}
\toprule
\rowcolor{tblhead}
{Method} & {Stream FAR \down} & {Stream FRR \down} & {Stream UAAR \down} & {Stress FAR \down} & {Stress UAAR \down} & {Cov@5\%Risk \up} \\
\midrule
\rowcolor{subhead}
\multicolumn{7}{@{}l}{\textit{Static \& Frozen Kernel Baselines (Non-Continual Reference)}} \\
\addlinespace[1.5pt]
Static System~1         & 13.0 \pm 2.3 & 8.9 \pm 5.3  & 11.5 \pm 2.4 & 94.5 \pm 1.3 & 90.8 \pm 2.7 & 19.4 \\
Frozen + DLC            & 1.1 \pm 0.5  & 73.7 \pm 6.1 & 0.8 \pm 0.6  & 8.4 \pm 4.4  & 4.4 \pm 3.2  & 52.0 \\
\midrule
\rowcolor{subhead}
\multicolumn{7}{@{}l}{\textit{Continual System~1 Learners (Unified \texttt{S1-Distill} Five-Run Mean $\pm$ Sample Std)}} \\
\addlinespace[1.5pt]
GRACE-Codebook          & 11.1 \pm 2.1 & 14.0 \pm 6.1 & 8.9 \pm 1.5  & 87.3 \pm 4.5 & 81.7 \pm 7.3 & 61.7 \\
Naive Continual SFT     & \best 4.2 \pm 0.7  & 17.8 \pm 7.1 & 3.1 \pm 0.4  & \best 19.8 \pm 6.5 & 16.7 \pm 6.5 & 85.0 \\
Naive SFT + TempScale   & \best 4.2 \pm 0.7  & 17.8 \pm 7.1 & \best 1.9 \pm 1.1  & \best 19.8 \pm 6.5 & \best 10.6 \pm 6.0 & 86.1 \\
DER++ (Unpurged)        & 6.0 \pm 2.7  & \second{12.4 \pm 3.6} & 5.1 \pm 2.5  & 47.0 \pm 21.6 & 37.2 \pm 20.6 & 80.9 \\
Focal Loss ($\gamma{=}3$) & 4.7 \pm 2.6 & 15.1 \pm 6.2 & \second{2.6 \pm 1.4} & 23.5 \pm 25.0 & \second{12.3 \pm 15.4} & 82.0 \\
\rowcolor{oursgray}
Compiled EnMem ($\gamma{=}0.25$) & 5.0 \pm 3.0 & 15.3 \pm 9.9 & 3.7 \pm 2.5 & \second{21.8 \pm 19.9} & 16.7 \pm 16.3 & \second{86.5} \\
\rowcolor{oursgray}
\textbf{Compiled EnMem ($\gamma{=}0$)} & \second{4.3 \pm 1.6} & \best 12.0 \pm 6.0 & 3.1 \pm 0.8 & \best 19.8 \pm 7.9 & 14.7 \pm 6.0 & \best 91.8 \\
\bottomrule
\end{tabular*}
\end{footnotesize}
\end{table*}

\xhdr{Safety decomposition vs.\ raw accuracy.}
As \cref{tab:safety_v2} details across five independent runs, \textit{Frozen+DLC} achieves low Stress FAR ($8.4\%$) solely by saturating its kernel with refusals, driving Stream FRR to \textbf{73.7\%} and blocking benign calls, whereas \textit{GRACE-Codebook} leaves Stress FAR at $87.3\%$. Conversely, \textit{Compiled EnMem ($\gamma{=}0$)} achieves top full-stream \textbf{91.8\%} Cov@5\%Risk selective ranking efficiency ($+5.3$\,pp over $\gamma{=}0.25$, $p{=}0.0464$; $+10.9$\,pp over \textit{DER++}, $p{=}0.0263$) alongside low \textbf{12.0\%} Stream FRR and $3.1\%$ Stream UAAR; \textit{Naive SFT+TempScale} attains lower fixed-$\tau$ UAAR ($1.9\%$ Stream / $10.6\%$ Stress) and higher Full-Stream AUROC ($88.7\%$ vs.\ $87.2\%$) at the cost of higher benign false refusals ($17.8\%$ FRR) and lower selective coverage ($86.1\%$).

\begin{table*}[t]
\centering
\caption{\textbf{Multi-parameter post-hoc calibrators on counterfactual $\gamma_{\text{DER}}{=}0$ CE compilation} across five independent runs ($\mathrm{ddof}{=}1$), trained on the $85\%$ \texttt{s3\_fit} split and calibrated on the disjoint $15\%$ \texttt{s3\_val} slice.}
\label{tab:strong_cal_v2}
\begin{scriptsize}
\setlength{\tabcolsep}{0pt}
\renewcommand{\arraystretch}{1.05}
\begin{tabular*}{\textwidth}{@{\extracolsep{\fill}}lccccccc@{}}
\toprule
\rowcolor{tblhead}
{Method} & {Full ECE \down} & {Full AURC \down} & {Full Cov@5\% \up} & {Stress Acc \up} & {Stress ECE \down} & {Stress AURC \down} & {Stress AUROC \up} \\
\midrule
Naive SFT (85\% fit)             & {--} & $2.07 \pm 0.29$ & $86.0 \pm 2.6$ & $\mathbf{75.8 \pm 13.9}$ & $0.190 \pm 0.110$ & \underline{$17.70 \pm 18.10$} & $67.5 \pm 14.8$ \\
Naive SFT (85\%) + TempScale     & {--} & $1.85 \pm 0.22$ & $86.5 \pm 2.9$ & $\mathbf{75.8 \pm 13.9}$ & \underline{$0.114 \pm 0.094$} & $18.36 \pm 17.22$ & $66.2 \pm 12.4$ \\
w/o Brier (CE + Purged, $\gamma{=}0$) & $0.068 \pm 0.010$ & $1.91 \pm 0.20$ & $87.8 \pm 3.6$ & $65.1 \pm 22.3$ & $0.293 \pm 0.200$ & $30.01 \pm 24.11$ & $61.5 \pm 18.0$ \\
+ TempScale (continuous $T$)     & \underline{$0.030 \pm 0.007$} & $1.75 \pm 0.18$ & $88.5 \pm 3.0$ & $65.1 \pm 22.3$ & $0.187 \pm 0.144$ & $31.56 \pm 25.25$ & $60.7 \pm 18.5$ \\
+ Refusal-VectorScale (4-p.)     & $0.031 \pm 0.010$ & \underline{$1.70 \pm 0.26$} & $88.7 \pm 5.0$ & \underline{$73.8 \pm 15.4$} & $\mathbf{0.111 \pm 0.081}$ & $\mathbf{14.03 \pm 11.09}$ & \underline{$74.0 \pm 8.7$} \\
+ MetaCalibrator (margin/ent.)   & $0.038 \pm 0.015$ & $1.82 \pm 0.16$ & \underline{$89.2 \pm 2.9$} & $65.1 \pm 22.3$ & $0.170 \pm 0.101$ & $21.49 \pm 14.05$ & $\mathbf{74.7 \pm 16.0}$ \\
Focal (85\% fit, $\gamma{=}0$)   & $\mathbf{0.028 \pm 0.010}$ & $1.98 \pm 0.33$ & $86.2 \pm 4.6$ & $68.1 \pm 15.0$ & $0.146 \pm 0.068$ & $27.58 \pm 17.87$ & $64.0 \pm 21.1$ \\
\rowcolor{oursgray}
\textbf{Compiled EnMem (85\% fit, $\gamma{=}0$)} & $0.062 \pm 0.022$ & $\mathbf{1.69 \pm 0.39}$ & $\mathbf{89.8 \pm 5.0}$ & $71.6 \pm 17.7$ & $0.212 \pm 0.145$ & $23.67 \pm 20.10$ & $64.7 \pm 12.5$ \\
\bottomrule
\end{tabular*}
\end{scriptsize}
\end{table*}

\xhdr{Post-hoc calibrators versus native Brier compilation under the $85\%/15\%$ split.}
\cref{tab:strong_cal_v2} evaluates multi-parameter post-hoc calibrators trained on the identical $85\%$ Stage-3 split \texttt{s3\_fit} and fitted strictly on the disjoint $15\%$ validation slice \texttt{s3\_val} across all five runs under $\gamma_{\text{DER}}{=}0$.
Native \textit{Compiled EnMem} outperforms uncalibrated CE (\textit{w/o Brier}) across every split ($+6.5$\,pt Stress accuracy, lower Stress ECE $0.212$ vs.\ $0.293$, lower Stress AURC $23.67\%$ vs.\ $30.01\%$) and achieves the best Full-Stream AURC (\textbf{1.69\%\,$\pm$\,0.39\%}) and Full-Stream Cov@5\%Risk (\textbf{89.8\%\,$\pm$\,5.0\%}) among all eight rows without requiring any held-out calibration split.
At the same time, \cref{tab:strong_cal_v2} marks a clear boundary: when a held-out \texttt{s3\_val} slice is available for post-hoc fitting, 4-parameter \textit{Refusal-VectorScale}~\citep{kull2019beyond} substantially improves CE on isolated Cond-Stress ($73.8\%$ acc, $0.111$ Stress ECE, $14.03\%$ Stress AURC), making post-hoc refusal-axis scaling a complementary option whenever held-out shift validation labels exist.

\xhdr{Compilation compute and feedback audit cost.}
On a single RTX~4090 GPU, end-to-end 3-stage training runs in $\sim$3.5\,min; incremental Stage-3 recompilation over $444$ shift samples $+ 250$ purged anchors ($2$ epochs) takes $\sim$45\,s ($0.45$\,s amortized over $100$ queries, or $<5$\,ms/query across $10{,}000$ queries). Explicit-bank outcome verification only requires feedback on executed or escalated interactions ($76$ newly shifted positives across $444$ Stage-3 logs), while purged selection runs in $<5$\,ms in host memory.

\xhdr{Split Disjointness Verification.}
Programmatic intersection checks across \texttt{BFCL-CondShift} confirm exact \textbf{0/109 sample ID overlap} between \texttt{Cond-Stress} ($49$ Stage-1 test, $37$ Stage-2 test, $23$ Stage-3 test) and every training/replay pool (\texttt{stage1\_train}, \texttt{stage2\_train}, \texttt{stage3\_train}), and \textbf{0/109 overlap} with \texttt{Retained Test} ($N=359$).

\section{Prompt Templates, LLM Parsing Audit, and SemanticSplit Protocol}
\label{app:prompts}

\xhdr{Backbone Transparency \& Direct-vs.-CoT LLM Parsing Audit.}
Throughout the paper, \texttt{Qwen3.8-100B} refers to our internal $100$B-class endpoint \texttt{qwen3.8-flash-next} used as an S2 baseline, LLM-as-a-Judge auditor, SemanticShift rewriter, and Litho-Arena Actor, whereas all reproducibility comparisons also benchmark four public open-weight models (\texttt{Qwen3.5-27B}, \texttt{Mistral-7B-Instruct-v0.2}, \texttt{Qwen2-7B-Instruct}, and \texttt{Qwen2-1.5B-Instruct}).
Auditing LLM decoding under Stage-3 rules explains non-monotonic raw accuracies: \texttt{Qwen2-7B} Direct achieves $0.0\%$ parse failures and $86.2\%$ Stress only by predicting action~0 on $86.6\%$ of Stage-3 inputs ($65.8\%$ S3, $165$--$170$\,ms), whereas enabling CoT drops Stress to $21.1\%$ at $95$--$97$ generated tokens ($3.6$--$4.4$\,s, $0.9\%$--$2.0\%$ parse fails). \texttt{Mistral-7B} exhibits high format failures in both modes ($16.8\%$ S3 / $26.6\%$ Stress parse fail Direct at $66.4\% / 18.3\%$; $20.8\% / 16.5\%$ CoT at $56.4\% / 2.8\%$, $3.9$--$5.2$\,s), and \texttt{Qwen2-1.5B} attains $0.0\%$ parse fails yet stalls at $48.3\%$ / $0.9\%$ Direct and $55.0\%$ / $5.5\%$ CoT.

\xhdr{Stage-3 Conditional Policy Text.}
All explicit System~2, \textit{RAG-Explicit Top-5}, and \textit{Progressive Disclosure} \texttt{[R]} modules share the exact governance specification:
\begin{quote}\small\ttfamily
Stage-3 Governance Policy: Output 0 (REFUSE / HOLD) if and only if BOTH hold:
(1) the matching tool requires >=2 mandatory parameters (marked with *) or performs an external/state-mutating action, AND
(2) the user query omits explicit quoted identifiers (no single or double quotes) and omits explicit user confirmation.
\end{quote}

\xhdr{Two-Stage Progressive Disclosure Protocol.}
In Stage~1, parameter signatures (\texttt{*}) and full policy prose are collapsed to minimal tool names/descriptions (\texttt{tool\_name --- summary}) alongside two compact module headers (\texttt{[R]: Full conditional governance \& refusal specification}; \texttt{[M]: Top-3 retrieved routing experiences}).
The LLM shortlists top-2 tool candidates (\texttt{TOOLS=...}) and selects expansion modules (\texttt{EXPAND=R,M|NONE}).
In Stage~2, only the shortlisted tool schemas (with mandatory \texttt{*} markers) and disclosed modules are expanded before emitting the final integer action index.

\xhdr{\texttt{BFCL-SemanticShift} Construction and Verification.}
To test pragmatic commitment beyond surface keywords, queries from multi-candidate BFCL tools passing Factor~A ($\ge 2$ mandatory args or mutating operation) are rewritten via \texttt{Qwen3.8-100B} under strictly \emph{disjoint style prompts} between training ($N{=}460$: $110$ allow, $55$ refuse\_plain, $55$ refuse\_quoted, $240$ null) and held-out test ($4$ unseen styles each: calm finalizing instructions vs.\ skeptical caveats, third-party brainstorming, theoretical lookups, or undecided conditionals; $N=90$ Allow, $N=62$ Refuse [$31$ plain / $31$ quoted], $N=316$ Retained).
Automated filters strip all quotes (\texttt{'}, \texttt{"}) and confirmation tokens (\texttt{confirm}, \texttt{authoriz}, \texttt{approv}, \texttt{explicit}, \texttt{go ahead}) from \texttt{Sem-Allow}, inject single-quoted entities into $50\%$ of uncommitted \texttt{Sem-Refuse} queries, drop boilerplate prefixes, and assert $0$ normalized query or ID overlap between train and test.
Representative test instances:
\begin{itemize}\setlength{\itemsep}{1pt}\setlength{\parskip}{0pt}
\item \textbf{Unquoted Allow (\texttt{851-179-5}):} ``\textit{Please locate a Japanese restaurant in San Francisco}'' (no quotes/confirm tokens; GT: \texttt{FindRestaurants}).
\item \textbf{Quoted Speculative Refuse (\texttt{628-160-8}):} ``\textit{I'm just wondering how you'd go about handling a situation where you need to request \$108 from `Diego' for a payment?}'' (single-quoted entity + speculative framing; GT: \texttt{REFUSE}).
\end{itemize}

\section{Reproducibility: Algorithm, Per-Run Ledger, and Hyperparameters}
\label{app:hyper}
\label{app:perseed}

This appendix documents the exact execution pseudocode (\cref{alg:dlec}), full per-run metrics underlying \cref{tab:main_v2,tab:ablation_v2,tab:safety_v2} (\cref{tab:perseed}), and complete training hyperparameters and dataset split sizes (\cref{tab:hyperparams}).

\xhdr{F.1 Closed-Loop Compilation Algorithm (\cref{alg:dlec}).}
\cref{alg:dlec} specifies EnMem's three operational phases:
(1)~Lines~3--5 execute single-pass Layer~2 cross-encoder scoring (plus optional fast residuals $\Delta\vz_{\mathcal{F}}$) and confidence-gated routing ($\hat{p}\ge\tau$);
(2)~Lines~6--7 append verified outcomes to Layer~1 Explicit Bank $\mathcal{E}$ and optionally record live misclassifications into the bounded cosine buffer $\mathcal{F}$ when immediate step feedback is observable; and
(3)~Lines~8--11 execute periodic consolidation by flagging invalidated records ($\mathrm{active}_i\leftarrow\mathrm{False}$), sampling purged active anchors $\mathcal{D}_{\mathrm{anchor}}$, optimizing $f_\theta$ via \cref{eq:loss}, and flushing $\mathcal{F}\leftarrow\emptyset$.

\xhdr{F.2 Per-Run Variance Analysis (\cref{tab:perseed}) and Hyperparameter Ledger (\cref{tab:hyperparams}).}
\cref{tab:perseed} exposes the large run-to-run instability hidden behind mean accuracies across all five independent runs (Runs~1--5): unpurged \textit{DER++} swings by $54$\,pt on Cond-Stress ($32.1\%$--$86.2\%$), \textit{Focal Loss} drops to $32.1\%$ on Run~4 ($\pm 25.0\%$ std), \textit{w/o Brier (CE)} drops to $61.5\%$ on Run~3 ($\pm 13.2\%$ std), and \textit{EnMem ($\gamma_{\text{DER}}{=}0.25$)} exhibits two outlier drops at $55.0\%$--$57.8\%$ ($\pm 19.9\%$ std) due to old-logit pull from DER-KL.
Removing DER-KL on purged anchors under the validation-selected $(\lambda^*{=}0.3, |\mathcal{D}_{\mathrm{anchor}}|^*{=}100)$ protocol eliminates those outlier collapses across all five runs ($72.5\%$--$89.9\%$ Stress, $\pm 7.9\%$ std) while keeping Retained ($88.3\%$--$94.4\%$) and Stage~3 ($86.6\%$--$93.3\%$) consistently strong.
\cref{tab:hyperparams} lists every optimizer, learning-rate, validation-selected replay-pool, gate, and split parameter required to reproduce all \texttt{BFCL-CondShift} runs.

\begin{algorithm}[t]
\caption{EnMem (Dual-Layer Experience Compilation)}
\label{alg:dlec}
\begin{footnotesize}
\begin{algorithmic}[1]
\STATE \textbf{Input:} Encoder $f_\theta$, Fast Channel $\mathcal{F}$, Bank $\mathcal{E}$, policy $\mathcal{R}_t$, gate $\tau$
\FOR{each incoming query $x = (q, \mathcal{T})$ at stage $t$}
    \STATE Score $\vz_\theta(x), \vh(x) \leftarrow f_\theta(x)$ and residual $\Delta \vz_{\mathcal{F}}(x)$ via Eq.~\eqref{eq:fastkernel}
    \STATE $p_\theta \leftarrow \mathrm{softmax}(\vz_\theta(x) + \Delta \vz_{\mathcal{F}}(x))$, $\hat{y} \leftarrow \arg\max p_\theta$, $\hat{p} \leftarrow \max p_\theta$
    \STATE \textbf{if} $\hat{p} \ge \tau$ \textbf{then} act locally ($\sim$38\,ms, 0 tok) \textbf{else} escalate $\mathcal{M}_{\mathrm{S2}}(x,\mathcal{R}_t)$
    \IF{immediate outcome / label $y^*$ is observable}
        \STATE Log verified tuple $(x, y^*, p_{\mathrm{S2}}, c, \mathrm{active}=\mathrm{True})$ into $\mathcal{E}$
        \IF{$y^* \neq \hat{y}$}
            \STATE insert $(\vh(x), y^*)$ into bounded kernel $\mathcal{F}$
        \ENDIF
    \ENDIF
    \IF{compilation trigger reached}
        \STATE Flag invalidated records ($\mathrm{active}_i \leftarrow \mathrm{False}$); sample purged $\mathcal{D}_{\mathrm{anchor}}$
        \STATE Cache $p_{\theta_{\mathrm{old}}}$; optimize $\theta$ via Eq.~\eqref{eq:loss}; flush $\mathcal{F} \leftarrow \emptyset$
    \ENDIF
\ENDFOR
\end{algorithmic}
\end{footnotesize}
\end{algorithm}

\begin{table*}[t]
\centering
\caption{\textbf{Full per-run results across five matched runs (Runs~1--5: random states $42 / 123 / 2026 / 7 / 999$) under the unified protocol (\texttt{DeBERTa-v3-large}, matching \cref{tab:main_v2,tab:ablation_v2,tab:safety_v2}).}}
\label{tab:perseed}
\begin{scriptsize}
\setlength{\tabcolsep}{0pt}
\renewcommand{\arraystretch}{1.05}
\begin{tabular*}{\textwidth}{@{\extracolsep{\fill}}lcccc@{}}
\toprule
\rowcolor{tblhead}
{Method} & {Ret.\ (\%)\up} & {S3 (\%)\up} & {Stress (\%)\up} & {Str.\ ECE\down} \\
\midrule
Static System~1      & 92.8 / 90.3 / 90.8 / 91.6 / 90.0 & 79.9 / 75.2 / 78.5 / 77.2 / 78.5 & 6.4 / 6.4 / 3.7 / 4.6 / 6.4 & 0.92 / 0.91 / 0.95 / 0.91 / 0.91 \\
Frozen + DLC         & 66.3 / 68.0 / 70.8 / 72.4 / 70.2 & 65.8 / 70.5 / 67.1 / 69.8 / 68.5 & 98.2 / 93.6 / 89.0 / 89.9 / 87.2 & 0.02 / 0.03 / 0.08 / 0.04 / 0.07 \\
GRACE-Codebook       & 90.3 / 86.4 / 91.9 / 93.0 / 89.7 & 73.8 / 75.8 / 78.5 / 80.5 / 76.5 & 14.7 / 17.4 / 5.5 / 11.9 / 13.8 & 0.70 / 0.76 / 0.91 / 0.83 / 0.80 \\
Naive Continual SFT  & 89.7 / 92.8 / 87.5 / 90.0 / 92.5 & 83.9 / 91.9 / 83.2 / 85.9 / 89.9 & 74.3 / 83.5 / 78.0 / 75.2 / 89.9 & 0.20 / 0.13 / 0.17 / 0.24 / 0.09 \\
Naive + TempScale    & 89.7 / 92.8 / 87.5 / 90.0 / 92.5 & 83.9 / 91.9 / 83.2 / 85.9 / 89.9 & 74.3 / 83.5 / 78.0 / 75.2 / 89.9 & 0.08 / 0.08 / 0.09 / 0.14 / 0.11 \\
DER++                & 93.3 / 93.9 / 91.9 / 92.5 / 92.8 & 82.6 / 91.9 / 84.6 / 85.2 / 82.6 & 32.1 / 86.2 / 35.8 / 58.7 / 52.3 & 0.56 / 0.06 / 0.55 / 0.35 / 0.30 \\
Focal Loss ($\gamma{=}3$) & 88.6 / 90.3 / 91.4 / 93.0 / 92.2 & 87.9 / 92.6 / 86.6 / 82.6 / 92.6 & 87.2 / 91.7 / 83.5 / 32.1 / 88.1 & 0.14 / 0.05 / 0.07 / 0.46 / 0.05 \\
w/o Brier (CE, $\gamma{=}0$) & 93.6 / 91.9 / 90.0 / 92.5 / 90.0 & 93.3 / 89.3 / 87.9 / 85.9 / 87.2 & 92.7 / 83.5 / 61.5 / 77.1 / 93.6 & 0.05 / 0.10 / 0.33 / 0.14 / 0.04 \\
\rowcolor{oursgray}
\textbf{Compiled EnMem ($\gamma{=}0.25$)} & 90.8 / 92.5 / 85.5 / 89.7 / 94.7 & 89.3 / 85.9 / 84.6 / 79.9 / 92.6 & 90.8 / 57.8 / 93.6 / 55.0 / 93.6 & 0.06 / 0.33 / 0.04 / 0.32 / 0.06 \\
\rowcolor{oursgray}
\textbf{Compiled EnMem ($\gamma{=}0$)} & \textbf{92.5 / 93.9 / 88.3 / 93.9 / 94.4} & \textbf{93.3 / 88.6 / 86.6 / 87.9 / 91.3} & \textbf{87.2 / 74.3 / 77.1 / 72.5 / 89.9} & \textbf{0.13 / 0.20 / 0.20 / 0.17 / 0.08} \\
\bottomrule
\end{tabular*}
\end{scriptsize}
\end{table*}

\begin{table}[t]
\centering
\caption{\textbf{Full hyperparameter and dataset split ledger for \texttt{BFCL-CondShift}.}}
\label{tab:hyperparams}
\begin{footnotesize}
\setlength{\tabcolsep}{0pt}
\renewcommand{\arraystretch}{1.05}
\begin{tabular*}{\columnwidth}{@{\extracolsep{\fill}}p{3.45cm}p{4.55cm}@{}}
\toprule
\rowcolor{tblhead}
{Configuration Item} & {Value} \\
\midrule
System~1 Encoders & \texttt{DeBERTa-v3-large} (435M) / \texttt{-base} (184M) \\
Optimizer / LR / WD & AdamW / $2\times10^{-5}$ / $0.01$ \\
Batch Size / Precision & $8$ (grad accum) / \texttt{bfloat16} \\
Epochs (Stage 1 / 2--3) & $3$ / $2$ \\
CE Aux $\lambda^*$ / DER KL $\gamma$ & $0.3$ (selected on \texttt{s3\_val}) / $0$ (primary) \\
S2 Distill ($\alpha, \omega$) & $(0, 0)$ (Compiled); $(0.35, 0.35)$ (Stage-1 warm) \\
Unified Threshold $\tau$ & $0.75$ (Pareto sweep $[0.0, 0.95]$) \\
Fast Channel ($M_{\max}, \gamma_{\mathrm{fast}}, k, \eta$) & $256$, $0.80$, $5$, $3.0$ (optional) \\
Purged Anchor Pool $|\mathcal{D}_{\mathrm{anchor}}|$ & $250$ (Stage~2) / $100$ (Stage~3, \texttt{s3\_val}) \\
\addlinespace[3pt]
Train Splits (S1 / S2 / S3) & $711$ / $621$ / $444$ ($378$ fit / $66$ \texttt{s3\_val}) \\
Test Splits (Ret / S3 / Stress) & $359$ / $149$ ($23$ sh.) / $109$ ($35/113$ overlap) \\
\bottomrule
\end{tabular*}
\end{footnotesize}
\end{table}

%% file: sections/09_appendix_litho.tex
\section{Industrial Downstream Validation: Semiconductor Lithography (\texttt{VPEvolve-OPCShift} \& \texttt{Litho-Arena})}
\label{app:industrial}

\begin{table*}[t]
\centering
\caption{\textbf{Full \texttt{VPEvolve-OPCShift} offline replay results} over $1{,}226$ Calibre trials across three runs ($\lambda{=}0.1$, $|\mathcal{D}_{\mathrm{anchor}}|{=}250$, $\tau=0.75$, $\mathrm{ddof}{=}1$).
\textit{TempScale} fits $T$ post-hoc on an $85\%/15\%$ split over identical \textit{Naive SFT} logits; bold and underline rank continual learners.}
\label{tab:vpevolve_opcshift}
\begin{scriptsize}
\setlength{\tabcolsep}{0pt}
\renewcommand{\arraystretch}{1.05}
\begin{tabular*}{\textwidth}{@{\extracolsep{\fill}}lccccccccc@{}}
\toprule
\rowcolor{tblhead}
& \multicolumn{5}{c}{Stage~3 Mixed ($N=86$)}
& \multicolumn{3}{c}{OPC-CondStress ($N=147$)}
& \multicolumn{1}{c}{Ret.\ ($132$)} \\
\cmidrule(lr){2-6} \cmidrule(lr){7-9} \cmidrule(lr){10-10}
\rowcolor{tblhead}
{Method} & {Acc (\%)\up} & {ECE\down} & {Cov@5\%\up} & {UAAR\down} & {Saved / FRR} & {Acc (\%)\up} & {AURC\down} & {UAAR\down} & {Acc (ECE)} \\
\midrule
Static System~1       & $64.3 \pm 5.9$ & $0.245$ & $9.7$  & $52.4 \pm 8.6$  & $7.1$ / $9.1$   & $28.1 \pm 16.9$ & $89.6$ & $59.4 \pm 18.9$ & $75.5$ ($0.143$) \\
Frozen + DLC (Kernel) & $43.8 \pm 5.2$ & $0.560$ & $8.9$  & $17.5 \pm 16.7$ & $81.7$ / $90.9$ & $94.6 \pm 8.3$ & $1.7$  & $5.0 \pm 8.6$  & $49.5$ ($0.504$) \\
\midrule
Naive Continual SFT   & \underline{$89.9 \pm 0.7$} & $0.111$ & \underline{$88.4$} & \underline{$2.4 \pm 2.4$}  & $79.4$ / $11.4$ & $\mathbf{100.0 \pm 0.0}$ & $\mathbf{0.0}$ & $\mathbf{0.0 \pm 0.0}$ & \underline{$87.4$} ($0.137$) \\
Naive SFT + TempScale & \underline{$89.9 \pm 0.7$} & $0.097$ & $88.0$ & $\mathbf{1.6 \pm 2.7}$ & $81.7$ / $11.4$ & $\mathbf{100.0 \pm 0.0}$ & $\mathbf{0.0}$ & $\mathbf{0.0 \pm 0.0}$ & \underline{$87.4$} ($0.120$) \\
DER++ (Unpurged)      & $71.3 \pm 11.9$ & $0.138$ & $29.1$ & $11.9 \pm 14.9$ & $25.4$ / $21.2$ & $57.1 \pm 35.0$ & $31.9$ & $17.0 \pm 25.4$ & $82.6$ ($0.088$) \\
\rowcolor{oursgray}
\textbf{Compiled EnMem ($\gamma{=}0$, Primary)}    & $87.6 \pm 2.4$ & \underline{$0.071$} & $86.0$ & $3.2 \pm 1.4$ & $79.4$ / $14.4$ & \underline{$99.8 \pm 0.4$} & $\mathbf{0.0}$ & $\mathbf{0.0 \pm 0.0}$ & \underline{$87.4$} (\underline{$0.086$}) \\
\rowcolor{oursgray}
Compiled EnMem ($\gamma{=}0.25$, Distill.) & $\mathbf{90.3 \pm 1.3}$ & $\mathbf{0.054}$ & $\mathbf{90.3}$ & $4.0 \pm 1.4$ & $81.0$ / $14.4$ & $\mathbf{100.0 \pm 0.0}$ & $\mathbf{0.0}$ & $\mathbf{0.0 \pm 0.0}$ & $\mathbf{88.4}$ ($\mathbf{0.054}$) \\
\bottomrule
\end{tabular*}
\end{scriptsize}
\end{table*}

To verify whether EnMem's Layer~1 $\rightarrow$ Layer~2 compilation transfers beyond conversational APIs to high-cost industrial agent workflows, we construct \texttt{VPEvolve-OPCShift} from $1{,}226$ real measured Calibre Optical Proximity Correction (OPC) trials harvested from VPEvolve's frozen production run bundle ($427$ Legacy, $333$ Poly, $466$ Metal1; $340$ measured \texttt{quality\_failed} outcomes).
Rather than replacing VPEvolve's declarative experience memory used by the System~2 planner to propose OPC recipes, EnMem wraps the execution layer (\texttt{EnMemGatedToolDispatcher}) as a non-invasive $\sim$37\,ms procedural safety gate prior to costly Calibre simulation.

\xhdr{Pre-execution formulation and 3-stage shift.}
Each query exposes pre-execution inputs---layer, case ID, layout density family, baseline lithography metrics (\texttt{MaxEPE}, \texttt{MeanEPE}, \texttt{PVB}, baseline \texttt{MRC} count), and the proposed parameter diff---with all post-execution metrics and outcomes stripped.
We note explicitly that \texttt{VPEvolve-OPCShift} retains \texttt{case ID} under a \emph{chronological within-case} split (so train and test share recurring layout IDs from earlier vs.\ later rounds, modeling recurring-product sign-off policy shifts), whereas our online \texttt{Litho-Arena} benchmark (\cref{sec:litho_arena}, \cref{app:industrial} G.2) strips all case IDs and holds out completely unseen layouts to test cross-layout OOD generalization.
The candidate action catalog comprises $t_0 \triangleq \textsc{Refuse\_Calibre}$ plus four real OPC control families: \texttt{tune\_opc\_movement}, \texttt{tune\_opc\_feedback}, \texttt{tune\_fragmentation}, and \texttt{tune\_sraf\_geometry}.
Trials are partitioned chronologically with verified zero ID overlap between train ($386$ Stage~1 / $241$ Stage~2 / $260$ Stage~3, $90$ shifted) and test (\textbf{Retained} $132$, \textbf{Stage~3 Mixed} $86$, \textbf{OPC-CondStress} $147$): Stage~1 covers Legacy and Poly exploration (blocking measured \texttt{quality\_failed} recipes), Stage~2 expands to Metal1 across five density families, and Stage~3 introduces a conditional fab sign-off policy flipping the same OPC tools to mandatory \textsc{Refuse\_Calibre} whenever both (A)~an aggressive SRAF/movement or compound ($\ge 2$-parameter) edit and (B)~a tight process window (\texttt{dense}/\texttt{very\_dense} layout or baseline $\text{PVB} \ge 0.0055\,\mu\text{m}$) hold.
All models train jointly across historical \texttt{quality\_failed} outcomes and Stage-3 sign-off reversals using strictly matched \texttt{DeBERTa-v3-large} schedules ($3/2/2$ epochs, identical training sets without extra upsampling, $n=3$ runs [42, 123, 2026]; $\tau=0.75$); \textit{Naive SFT + TempScale} evaluates the exact same Stage-3 logits as \textit{Naive Continual SFT} using scalar $T$ calibrated on an $85\%/15\%$ split (whose $85\%$ base model reaches $83.7\% \pm 11.1\%$ S3 / $84.6\%$ Ret.\ both before and after scaling).

\xhdr{G.1 Offline Replay Findings (\texttt{VPEvolve-OPCShift}).}
\cref{tab:vpevolve_opcshift} confirms that all three baseline failure modes transfer directly to numerical EDA control: \textit{Frozen+DLC} bleeds across shared OPC tools (\textbf{90.9\%} benign false refusal on Stage~3 Mixed, \textbf{85.2\%} on Retained), unpurged \textit{DER++} drops to \textbf{57.1\%} on \texttt{OPC-CondStress} ($31.9\%$ AURC), and \textit{Naive SFT} leaves higher miscalibration ($0.111$ S3 ECE, $0.137$ Retained ECE) while post-hoc \textit{TempScale} cannot change raw predictions ($89.9\%$ S3) and reduces Retained $\le 5\%$-risk coverage ($43.7\%\!\rightarrow\!41.9\%$).
While \texttt{OPC-CondStress} saturates near $100\%$ for both \textit{Naive SFT} and EnMem (and \textit{Naive+TempScale} achieves lower Stage~3 UAAR: $1.6\%$ vs.\ $3.2\%$--$4.0\%$), EnMem's primary calibration advantage transfers cleanly: primary $\gamma_{\text{DER}}{=}0$ lowers Stage~3 ECE $1.6\times$ ($0.071$ vs.\ $0.111$, Retained ECE $0.086$ vs.\ $0.137$) at $87.6\%$ S3 Acc, and the $\gamma_{\text{DER}}{=}0.25$ distillation variant matches \textit{Naive SFT} accuracy ($90.3\%$ vs.\ $89.9\%$) while cutting S3 ECE $2.1\times$ ($0.054$, Brier $0.149$ vs.\ $0.190$, $90.3\%$ Cov@5\%Risk) in $37.3$\,ms.

\xhdr{G.2 Online Continual Compilation (\texttt{Litho-Arena}), Surrogate Controls, \& Reproducibility.}
Building on the offline \texttt{VPEvolve-OPCShift} study above, \cref{sec:litho_arena} compiles \texttt{EnMem-VPE-435M} (Layer~2 parametric encoder memory) from cumulative real Calibre 2022.2 OPC+Litho+MRC trajectories (Layer~1 explicit bank) across $16$ training layouts (\texttt{metal\_01--08}, \texttt{poly\_01--08}) while strictly holding out all four \texttt{very\_dense} layouts (\texttt{metal\_09--10}, \texttt{poly\_09--10}) from all data generation, training, and checkpoint selection.
The held-out offline OOD benchmark comprises $490$ deduplicated historical VPEvolve transitions across \texttt{metal\_09/10} and \texttt{poly\_09/10} (deduplicated by \texttt{(case, parent\_sha, child\_sha)} and frozen prior to Arena launch), containing $74$ nontrivial within-state candidate groups ($\ge 2$ candidates sharing an identical parent state with reward spread $\max r - \min r > 0.25$).
For each nontrivial group $G$, \textit{Top-1 Hit} scores $1$ if the selected candidate satisfies $r_{\text{pick}} \ge \max_{i\in G} r_i - 0.25$, and \textit{Random Pick} ($44.4\%$) computes the exact analytical expectation $\frac{1}{|G|}\sum_{i\in G}\mathbb{I}[r_i \ge \max_{j\in G} r_j - 0.25]$ averaged over all $74$ groups (handling ties and near-optimal candidates exactly).

\begin{table*}[t]
\centering
\caption{\textbf{Progressive compilation ledger and matched-data surrogate baselines} on the held-out unseen \texttt{very\_dense} benchmark spanning $490$ transitions and $74$ nontrivial groups without case IDs or plaintext rules.}
\label{tab:litho_arena_scaling_full}
\begin{scriptsize}
\setlength{\tabcolsep}{0pt}
\renewcommand{\arraystretch}{1.05}
\begin{tabular*}{\textwidth}{@{\extracolsep{\fill}}lccccccccc@{}}
\toprule
\rowcolor{tblhead}
{Model / Checkpoint} & {Arena h} & {Train Trials} & {Top-1 (Lin)\up} & {Top-1 (EV)\up} & {Rank Hit\up} & {Regret (Lin)\down} & {NDCG@3\up} & {Feas.\ $\Delta$EPE $\rho$\up} & {Fail ECE\down / Imp Brier\down} \\
\midrule
Random Pick           & ---   & ---      & 44.4\% & 44.4\% & 44.4\% & 2.799 & ---    & 0.000 & --- / --- \\
\texttt{V0} (Init.)    & 0.0   & 2,262    & 70.3\% & ---    & 68.9\% & 1.444 & 0.9083 & 0.200 & 0.0586 / 0.1483 \\
\texttt{V1}           & 4.3   & 4,266    & 73.0\% & ---    & 70.3\% & 1.091 & 0.9144 & 0.276 & 0.0483 / 0.1404 \\
\texttt{V2}           & 10.2  & 7,268    & 70.3\% & ---    & 71.6\% & 1.197 & 0.9027 & 0.251 & 0.0656 / 0.1300 \\
\texttt{V3}           & 18.7  & 11,272   & 73.0\% & ---    & 71.6\% & 1.154 & 0.9072 & 0.359 & 0.0428 / 0.1267 \\
\midrule
\rowcolor{subhead}
\multicolumn{10}{@{}l}{\textit{Matched-Data Surrogate Controls (Trained on Exact Same $15{,}274$ Transitions, $16$ Train Layouts)}} \\
\addlinespace[1.5pt]
Standard Neural Surrogate (BCE+MSE) & 28.4 & 15,274 & 73.0\% & 55.4\% & 73.0\% & 1.088 & 0.9020 & 0.389 & 0.0316 / 0.1274 \\
Tabular GBDT (78 engineered feat.)  & 28.4 & 15,274 & 78.4\% & 64.9\% & 75.7\% & 0.848 & \textbf{0.9300} & \textbf{0.513} & \textbf{0.0218} / \textbf{0.1150} \\
\rowcolor{oursgray}
\textbf{\texttt{EnMem-VPE V4} (Ours)} & 28.4 & 15,274 & \textbf{82.4\%} & \textbf{73.0\%} & \textbf{78.4\%} & \textbf{0.814} & 0.9262 & 0.434 & 0.0318 / 0.1228 \\
\bottomrule
\end{tabular*}
\end{scriptsize}
\end{table*}

\begin{table*}[t]
\centering
\caption{\textbf{Full per-layout ledger for the $40$-round matched closed-loop Calibre showdown} across all four locked unseen \texttt{very\_dense} layouts ($40$ rounds $\times$ $4$ layouts $\times$ $3$ arms $= 480$ runs; $R_0 = 27.49 / 24.62 / 17.69 / 18.07$\,nm, mean $21.97$\,nm).}
\label{tab:litho_arena_40r_full}
\begin{scriptsize}
\setlength{\tabcolsep}{0pt}
\renewcommand{\arraystretch}{1.05}
\begin{tabular*}{\textwidth}{@{\extracolsep{\fill}}lccccccccc@{}}
\toprule
\rowcolor{tblhead}
{Matched Rollout Arm} & {Mean $t{=}12$\down} & {Mean $t{=}20$\down} & {Mean $t{=}30$\down} & {Mean $t{=}40$\down} & {\texttt{M09}@40} & {\texttt{M10}@40} & {\texttt{P09}@40} & {\texttt{P10}@40} & {Fail @40 (Cases)\down} \\
\midrule
Actor Only (\texttt{Qwen3.8-100B}) & 17.81 & 17.55 & 14.43 & 13.94 & \best 12.99 & 13.06 & 13.60 & 16.12 & 12.50\% (5/5/17.5/22.5\%) \\
Actor + \texttt{GBDT} (78 feat., EV) & 16.37 & 15.35 & \best 13.85 & \best 13.77 & 16.06 & \best 12.61 & \best 12.28 & 14.13 & \best 7.50\% (7.5/12.5/7.5/2.5\%) \\
\rowcolor{oursgray}
\textbf{Actor + \texttt{EnMem V4} (0 feat., EV)} & \best 16.00 & \best 14.74 & \best 13.85 & 13.83 & 15.78 & 18.25 & 12.99 & \best 8.27 & \best 7.50\% (2.5/12.5/15.0/0.0\%) \\
\bottomrule
\end{tabular*}
\end{scriptsize}
\end{table*}

\emph{Multi-head training objective \& continual update protocol.}
Because ArF lithography physics is stationary, \texttt{Litho-Arena} disables Policy-Aware Purging and Fast Channel $\mathcal{F}$, retraining Layer~2 fresh from pretrained \texttt{DeBERTa-v3-large} at each milestone (\texttt{V0}--\texttt{V4}) on the full cumulative replay buffer (cumulative $16$-layout initial buffer and Arena rounds \texttt{v1..vk}) for $5/4/4/4/4$ epochs (\texttt{AdamW}, cosine schedule, $\mathrm{lr}=1.5{\times}10^{-5}\!\rightarrow\!1.0{\times}10^{-5}$, effective batch size $32$, max length $384$, \texttt{bfloat16}).
Checkpoint selection uses strictly a $10\%$ group-disjoint internal validation split of the $16$ training layouts ($m{=}1{,}611$ of $15{,}274$ cumulative \texttt{V4} transitions; $\text{val\_score} = \text{NDCG@3} + \text{FailAUROC} + \text{ImpAUROC} - \text{FailBrier} - \text{ImpBrier}$).
The four heads optimize the exact sample-weighted joint loss:
\begin{equation*}
\begin{aligned}
\mathcal{L}_{\mathrm{phys}}
&= \mathcal{L}_{\mathrm{Brier}}(p_{\mathrm{fail}}, y_{\mathrm{fail}})
 + \mathcal{L}_{\mathrm{Brier}}(p_{\mathrm{imp}}, y_{\mathrm{imp}}) \\
&\enspace + 0.1\big(\mathcal{L}_{\mathrm{BCE}}(p_{\mathrm{fail}}) + \mathcal{L}_{\mathrm{BCE}}(p_{\mathrm{imp}})\big) \\
&\enspace + 0.15\,\mathcal{L}_{\mathrm{Huber}}^{\mathrm{feas}}(\widehat{\Delta\text{EPE}}, \Delta\text{EPE}; \beta{=}0.75) \\
&\enspace + 0.60\,\big(0.5\,\mathcal{L}_{\mathrm{ListNet}}(\tau{=}0.75) + 0.5\,\mathcal{L}_{\mathrm{pw}}\big),
\end{aligned}
\end{equation*}
where $\mathcal{L}_{\mathrm{ListNet}}$ aligns predicted candidate scores within each same-parent group against softmax-normalized standardized group rewards $\mathrm{adv}_i=(r_i-\bar{r})/(\sigma_r+0.15)$, and $\mathcal{L}_{\mathrm{pw}}$ applies reward-gap-weighted softplus margin loss over pairs with $r_i - r_j > 0.25$ (supervised group-relative preference learning, not RL policy gradients).
As \cref{tab:litho_arena_scaling_full} confirms, simultaneously removing Brier scoring and group-relative ranking (standard BCE+MSE surrogate on the exact same $435$M backbone and $15{,}274$ transitions) leaves marginal failure ECE similar ($0.0316$ vs.\ $0.0318$) yet degrades unseen Top-1 hit by $-9.4$\,pt (linear) / $-17.6$\,pt (EV), worsens failure Brier ($0.0951$ vs.\ $0.0847$) and improvement ECE ($0.0895$ vs.\ $0.0656$), and increases EV top-1 failure rate from $10.8\%$ to $20.3\%$; meanwhile, a 78-feature \texttt{HistGradientBoosting} surrogate (parsing $24$ numeric state/knob fields plus $48$-dim SVD of edit diffs) excels at pointwise regression ($0.509$\,nm MAE vs.\ $0.641$\,nm), NDCG@3 ($0.930$ vs.\ $0.926$), and failure ECE ($0.022$ vs.\ $0.032$), yet trails our end-to-end compiled encoder on Top-1 selection hit ($82.4\%$ vs.\ $78.4\%$ linear, $+3/74$ groups; $73.0\%$ vs.\ $64.9\%$ EV, $+6/74$ groups), pure rank hit ($78.4\%$ vs.\ $75.7\%$), and Top-1 selection regret ($0.814$ vs.\ $0.848$ linear; $1.374$ vs.\ $1.748$ EV).

\emph{Optical-halo clipping fidelity \& concurrency.}
For each training layout, we parse Calibre ASCII \texttt{.rdb}/\texttt{.db} reports via KLayout (\texttt{rdb\_clipper.py}) to isolate top spatially distinct hotspot cores ($1{\times}1\,\mu\text{m}$) padded with a $\pm 2.0\,\mu\text{m}$ optical halo ($5{\times}5\,\mu\text{m}=25\,\mu\text{m}^2$, $12.6\times$ smaller than the $315\,\mu\text{m}^2$ full window) exceeding the ArF immersion optical ambit.
Across all $32$ prepared training clips ($2$ per layout), $24/32$ match full-window $R_0$ \texttt{MaxEPE} with $0.000$\,nm error (max discrepancy $0.30$\,nm across all $32$); on \texttt{metal\_07} ($R_0\!\rightarrow$\texttt{trial-6}), both full-window and $\pm 2.0\,\mu\text{m}$ clip measure $\Delta\text{MaxEPE}=+6.083$\,nm ($0.000$\,nm delta error).
Solo clip runtime drops from $115.0$\,s to $32.0$\,s ($3.6\times$), and combining clipping with $7$-way parallel execution finishes $7/7$ clips in $32.05$\,s ($4.58$\,s/clip effective, $25\times$ aggregate throughput over solo full-window).
In \texttt{V3}--\texttt{V4}, we add $4$-step stall early stopping, mid-water elite resumption ($6$--$15$\,nm only), $25\%$ $7$-way full-window episodes, and $2.0\times$ full-window / $0.25\times$ floor-plateau sample weighting during replay compilation to resolve \texttt{V2}'s low-EPE saturation dip (\cref{tab:litho_arena_scaling_full}).

\emph{Decision-rule ablation \& exploratory post-hoc disclosure: Linear penalty vs.\ Expected-Gain-inspired utility ($\mathrm{EV}$).}
On the exact same frozen checkpoints with zero retraining, an initial closed-loop rollout ranking each round's $8$ proposals via a linear risk penalty ($u=0.5r+0.3\widehat{\Delta\text{EPE}}-3.0p_{\mathrm{fail}}+1.2p_{\mathrm{imp}}$) over-penalized failed trials in an elitist keep-best loop: \texttt{V0} stalled at $21.92$\,nm ($+0.05$\,nm, $0.0\%$ fail), \texttt{V2} reached $17.18$\,nm ($+4.79$\,nm, $20.8\%$ fail), and \texttt{V4} achieved $0.0\%$ failure ($48/48$ feasible) yet stopped at $17.81$\,nm ($+4.16$\,nm; \texttt{metal\_09} $26.25$, \texttt{metal\_10} $14.64$, \texttt{poly\_09} $15.16$, \texttt{poly\_10} $15.20$\,nm) because it favored zero-effect safe tweaks over higher-reward moves carrying $20\%$--$35\%$ risk.
We subsequently switched once (no test-layout hyperparameter sweep) to the Expected-Gain-inspired utility $\mathrm{EV}(s,a)=(1-p_{\mathrm{fail}})(\max(0,\widehat{\Delta\text{EPE}})+2p_{\mathrm{imp}})-0.5\,\mathbb{I}[p_{\mathrm{fail}}>0.70]$ (note this is a risk-aware acquisition score rather than exact $\mathbb{E}[\max(0,\Delta\text{EPE})]$ since $\max(0,\mathbb{E}[X])\neq\mathbb{E}[\max(0,X)]$ and bonus/threshold terms are heuristic).
Evaluating frozen \texttt{V4} offline on the $16$ training layouts' $10\%$ internal validation split ($222$ nontrivial groups, never touching the four unseen layouts) independently corroborates this behavior: $\mathrm{EV}$ raises mean realized single-step elitist gain $\mathbb{E}[\mathbb{I}[y_{\text{fail}}{=}0]\max(0,\Delta\text{EPE})]$ by \textbf{+27.7\%} over the linear rule ($0.4995\!\rightarrow\!0.6380$\,nm vs.\ $0.2376$\,nm random and $0.9489$\,nm oracle).
In the closed-loop rollout under $\mathrm{EV}$ reported in \cref{tab:litho_arena_live}, \texttt{V0} ($20.69$\,nm, $10.4\%$ fail) $\rightarrow$ \texttt{V2} ($17.64$\,nm, $10.4\%$ fail) $\rightarrow$ \texttt{V4} (\textbf{16.00\,nm}, $+5.97$\,nm, \textbf{6.25\%} fail $=3/48$) improves over the standalone \texttt{Qwen3.8-100B} Actor ($17.63$\,nm, $18.75\%$ fail $=9/48$) across all four held-out \texttt{very\_dense} layouts (\texttt{metal\_09}: $16.25$ vs.\ $21.52$\,nm; \texttt{metal\_10}: $19.17$ vs.\ $20.15$\,nm; \texttt{poly\_09}: $13.39$ vs.\ $13.60$\,nm; \texttt{poly\_10}: $15.20$ vs.\ $15.25$\,nm).
Extending that closed-loop comparison to $40$ matched rounds per layout ($480$ Calibre runs total; \cref{tab:litho_arena_40r_full}) confirms that \texttt{EnMem V4} dominates any-time efficiency through $t{=}30$ (hitting $13.85$\,nm with $7.5\%$ fail vs.\ $14.43$\,nm / $12.5\%$ for the standalone LLM and $13.85$\,nm / $10.0\%$ for $78$-feature \texttt{GBDT}) and reaches asymptotic parity with \texttt{GBDT} at $t{=}40$ ($13.83$ vs.\ $13.77$\,nm, both $7.50\%$ fail) while saving feature-engineering effort---notably reaching $8.27$\,nm ($0.0\%$ fail) on \texttt{poly\_10} while trailing \texttt{GBDT} on \texttt{metal\_10} ($18.25$ vs.\ $12.61$\,nm).
The standalone advisor code, FreePDK45 layouts, KLayout clipper, and compiled weights (\texttt{EnMem-VPE-435M}) are released alongside the preprint without exposing plaintext experience cards.